\documentclass[11pt]{article}
\usepackage[preprint]{acl}

\usepackage{times}
\usepackage{latexsym}
\usepackage[T1]{fontenc}
\usepackage[utf8]{inputenc}
\usepackage{microtype}
\usepackage{inconsolata}
\usepackage{graphicx}

\usepackage{booktabs}
\usepackage{multirow}
\usepackage{amsmath}
\usepackage{amssymb}
\usepackage{fvextra}
\usepackage[breakable,skins]{tcolorbox}
\usepackage{needspace}
\usepackage{enumitem}

\PassOptionsToPackage{table}{xcolor}
\usepackage{xcolor}
\usepackage{tabularx}
\usepackage{colortbl}

\title{TandemMem: Sparse-Write, Tandem-Read Memory\\for Multi-Party Conversations}
\author{
  Zhengda Jin$^{1*}$,\enspace
  Bingbing Wang$^{1,2*}$,\enspace
  Jing Li$^{2}$,\enspace
  Ruifeng Xu$^{1,3\dagger}$,\enspace
  Min Zhang$^{1}$ \\[0.4em]
  \normalfont $^{1}$Harbin Institute of Technology, Shenzhen, China \\
  \normalfont $^{2}$The Hong Kong Polytechnic University, Hong Kong, China \\
  \normalfont $^{3}$Shenzhen Loop Area Institute, Shenzhen, China
}

\begin{document}
\maketitle
\begingroup
  \renewcommand\thefootnote{\fnsymbol{footnote}}
  \footnotetext[1]{Equal contribution.}
  \footnotetext[2]{Corresponding author.}
\endgroup

\begin{abstract}
Long-term memory for multi-party conversations must connect contributions across speakers without losing the original conditions under which they hold.
Recent systems organize facts, profiles, or evidence chains, but recovering relevant sources and selecting a complete answer context are different problems.
We introduce \textbf{TandemMem}, a \emph{sparse-write, tandem-read} framework that separates raw retention from contextual annotation and makes note-evidence dependencies explicit during context assembly.
At write time, all messages remain searchable, while fixed memory-demand queries select neighborhoods for source-backed context interpretation.
At read time, bidirectional retrieval and a single-pass planner collect complementary evidence, while purpose-aware reranking and route-aware composition admit selected notes together with their complete source messages.
Under a shared evaluation protocol with GPT-4.1-mini, TandemMem reaches 61.08\% accuracy on EverMemBench and 54.63\% on GroupMemBench, outperforming seven baselines while building EverMemBench in 1.51 hours using 0.79M write-input tokens.
Ablations further confirm the gains from selective annotation, planning, and source-dependent assembly.
\end{abstract}

\section{Introduction}
\label{sec:intro}
As large language model (LLM) agents become teammates, long-term memory must track shared team context beyond individual preferences: evolving decisions, responsibilities, scoped rules, and member styles.
Recent benchmarks test interleaved group chats via role, time, and cross-speaker queries \citep{hu2026evaluating,yang2026groupmembench}.

\begin{figure*}[t]
\centering
\includegraphics[width=\textwidth]{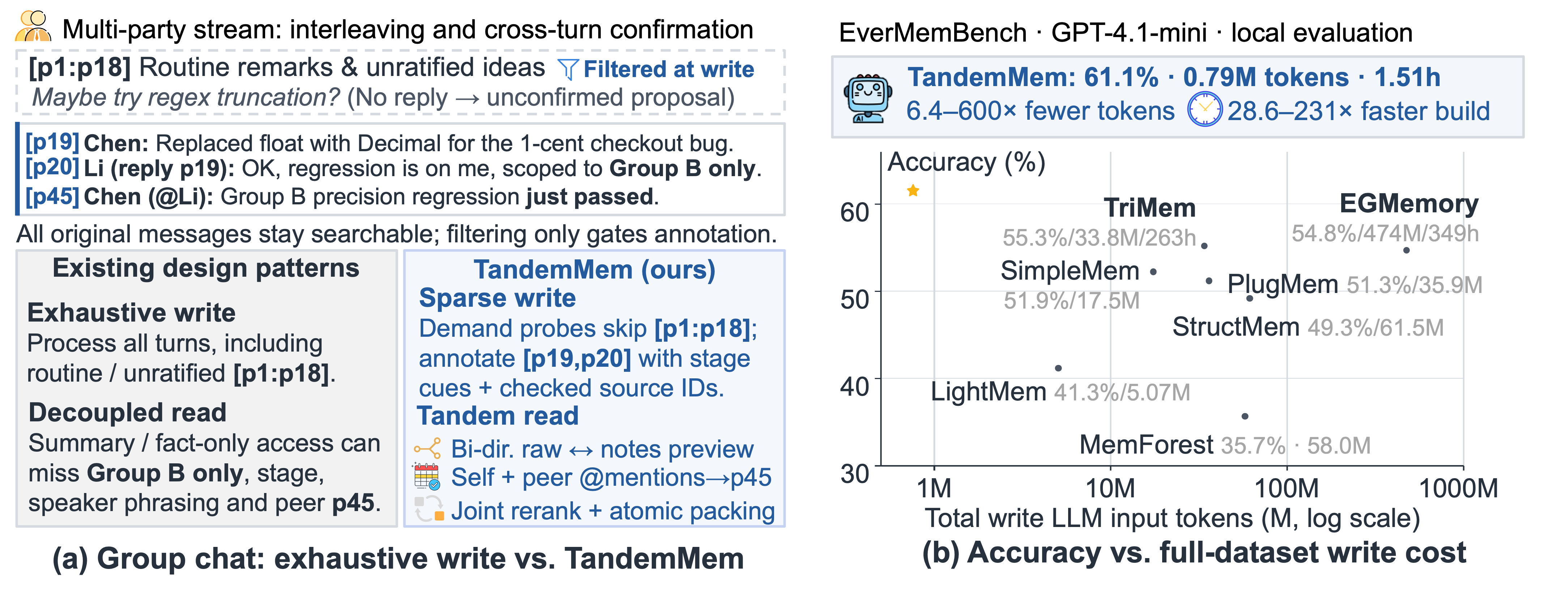}
\caption{\textbf{TandemMem overview and construction trade-offs.}
(a) Sparse contextual annotation and tandem note-source selection.
(b) EverMemBench accuracy versus write-input tokens with GPT-4.1-mini.}
\label{fig:intro}
\end{figure*}

In group chats, a collaborative update often spans multiple turns, as one participant proposes a change, another accepts a scoped responsibility, and a later report confirms an outcome.
Existing memory systems condense this history into compact units, structures, or graphs, and several further support source recovery or revision tracking \citep{fang2026lightmem,liu2026simplemem,wang2026memforest,xu2026structmem,yang2026plugmem,sun2026rethinking,lu2026propose}.
The remaining gap is therefore not a lack of raw links, since retrieval and expansion alone do not ensure that an interpretation and its mandatory originals survive budgeted context selection together.
As Figure~\ref{fig:intro}a illustrates, reading a commitment requires the turn defining its object and scope, yet retaining all originals does not warrant running generative annotation over routine chitchat.
This motivates us to ask \emph{how group memory can construct selective, reusable contextual notes while preserving their essential originals inside a tightly budgeted answer context}.

To address this, we introduce \textbf{TandemMem}, a \emph{sparse-write, tandem-read} framework that keeps a searchable raw archive and uses context notes as companion indices.
To capture cross-turn semantics without annotating chitchat, \emph{demand-gated selective indexing} uses fixed memory-demand queries to distill context notes anchored to full source paragraphs, preserving proposals, confirmations, and completions where supported.
To gather distributed evidence without multi-round search, \emph{bidirectional preview and scoped planning retrieval} combines parallel raw and note search, reverse lookup, and single-pass planning across team-fact, personal-work, and personal-style routes with purpose-aware reranking.
Because detached summaries fail when qualifying wording is lost, \emph{atomic tandem-unit packing and answer generation} admits each selected note with its complete source messages as an indivisible \emph{tandem unit} and deduplicates shared sources before answering.
Versus seven training-free baselines using GPT-4.1-mini, TandemMem improves accuracy from 55.25\% to 61.08\% on EverMemBench and from 50.47\% to 54.63\% on GroupMemBench.
As Figure~\ref{fig:intro}b shows, on EverMemBench this gain uses 6.4--600.1$\times$ fewer write-input tokens and cuts build time by 28.6--231.4$\times$.
Our contributions are:
\begin{itemize}
    \item We introduce \textbf{TandemMem}, separating complete raw retention and native reply links from demand-gated contextual indexing anchored to verbatim source paragraphs.
    \item We couple bidirectional lookup, single-pass planning, and purpose-aware reranking with atomic tandem-unit packing so selected notes always carry their required originals.
    \item On EverMemBench and GroupMemBench, TandemMem surpasses seven training-free baselines while cutting construction tokens and time by orders of magnitude, supported by ablations and multi-backbone studies.
\end{itemize}

\section{Related Work}
\label{sec:related}
\paragraph{Long-term and efficient conversational memory.}
Long-horizon dialogue benchmarks require agents to recall information across sessions, reason over time, and distinguish current from outdated knowledge \citep{maharana2024evaluating,wu2025longmemeval}.
Early LLM memory systems establish external memory streams with periodic reflection~\citep{park2023generative}, OS-inspired virtual context paging~\citep{packer2023memgpt}, and forgetting-based updating~\citep{zhong2024memorybank}.
Subsequent work organizes evolving memories via neurobiologically inspired graph indexing~\citep{gutierrez2024hipporag}, temporal knowledge graphs~\citep{rasmussen2025zep}, dynamic linked notes~\citep{xu2025amem}, and scalable consolidation~\citep{chhikara2025mem0}.
To manage growing histories efficiently, existing systems apply filtering, compression, or structural consolidation across different granularities.
LightMem combines lightweight sensory filtering, topic-aware short-term organization, and offline sleep-time consolidation \citep{fang2026lightmem}, whereas SimpleMem compresses interactions into compact multi-view units through semantic synthesis \citep{liu2026simplemem}.
MemForest partitions memory into event-centric units and progressively merges redundant nodes \citep{wang2026memforest}, StructMem organizes events and interactions into structured memory \citep{xu2026structmem}, and PlugMem constructs a knowledge-centric graph of propositional and prescriptive knowledge \citep{yang2026plugmem}.
While these methods improve compactness and efficiency, filtering, compressing, or restructuring dialogue without explicit source dependencies risks dropping supporting turns, whereas TandemMem retains a searchable raw archive and adds selective demand-gated notes with mandatory source links.

\begin{figure*}[t]
\centering
\includegraphics[width=\textwidth]{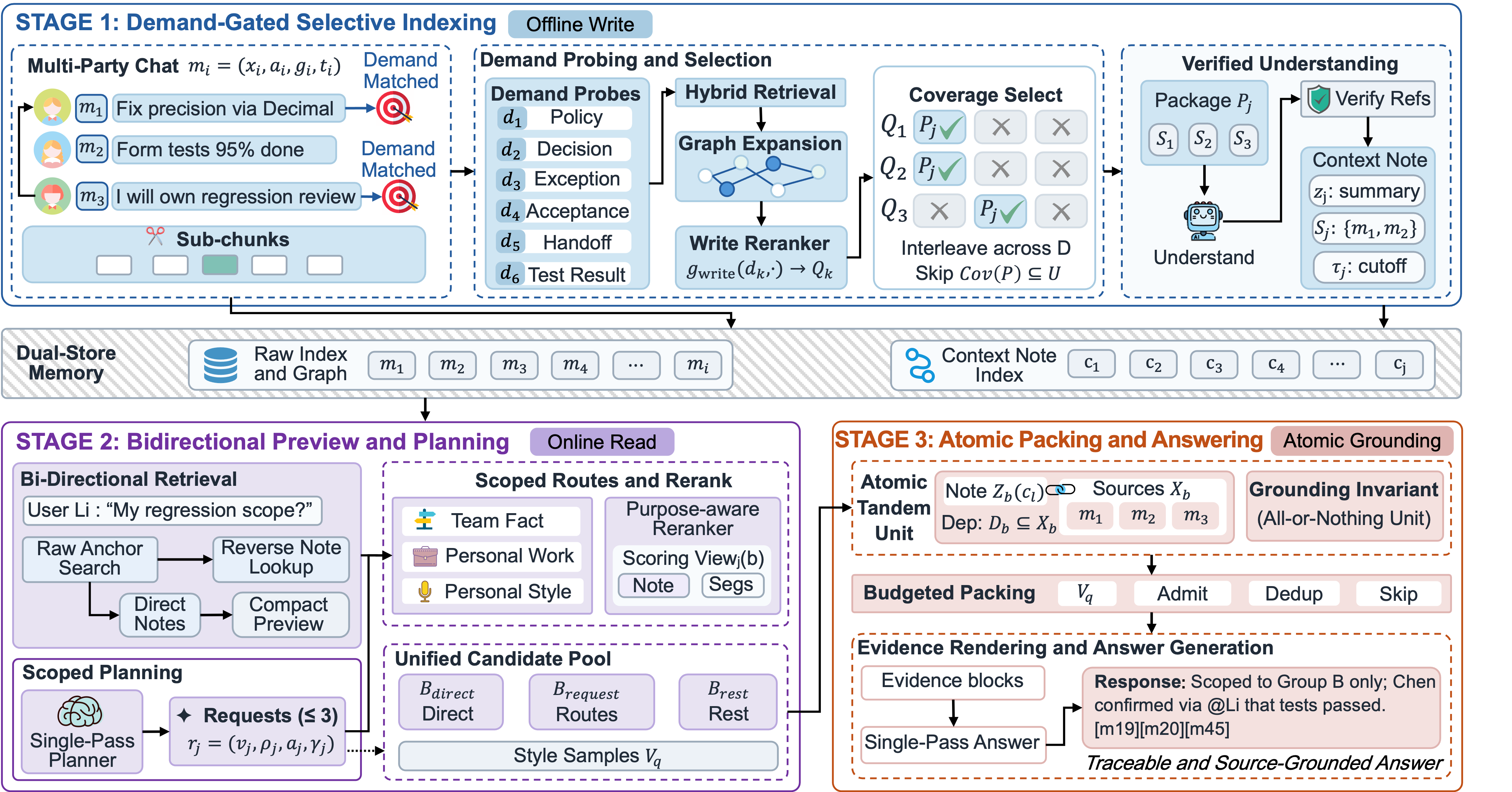}
\caption{\textbf{TandemMem framework.}
Demand-gated indexing creates source-backed context notes; bidirectional retrieval and single-pass planning gather evidence for budgeted, atomic note-source packing.}
\label{fig:method}
\end{figure*}

\paragraph{Multi-party memory and provenance-aware access.}
EverMemBench and GroupMemBench foreground cross-participant attribution, evolving decisions, and role-conditioned interpretation \citep{hu2026evaluating,yang2026groupmembench}.
TriMem maintains original dialogue, extracted facts, and synthesized profiles, using retrieved facts as anchors to recover source dialogue and associated profiles \citep{sun2026rethinking}.
EGMemory preserves message-level evidence, tracks active states and revision histories, and adaptively navigates evidence using conversational structure \citep{lu2026propose}.
Although TriMem and EGMemory support source recovery and navigation, linked records alone do not combine selective annotation with budgeted retention of complete note-source sets, whereas TandemMem pairs bidirectional preview and scoped planning with purpose-aware reranking and atomic tandem-unit packing for faithful verification.

\section{TandemMem Method}
\label{sec:method}
Given a chronological multi-party chat archive $\mathcal{H}$ with reply links $\mathcal{R}$ and a query $(q,u)$ with optional asker identity $u$, the task is to index the history offline and generate a grounded answer $y$ within a context budget $B_{\mathrm{answer}}$.
\textbf{TandemMem} (Figure~\ref{fig:method}) constructs a dual-store memory $\mathcal{M}=(\mathcal{H},\mathcal{C},\mathcal{R})$ that separates complete raw retention $\mathcal{H}$ and reply links $\mathcal{R}$ from selective source-backed context notes $\mathcal{C}$.
In \textbf{Demand-Gated Selective Indexing}, an understanding model $f_{\mathrm{read}}$ inspects demand-matched conversation packages to output $\mathcal{C}$.
During \textbf{Bidirectional Preview and Planning}, raw-and-note search with reverse lookup builds a preview for planner $f_{\mathrm{plan}}$ to emit priority source IDs and supplemental requests across team-fact, personal-work, and personal-style routes.
Under \textbf{Atomic Packing and Answering}, selected notes and mandatory sources are deduplicated into an evidence view $E_q$ within $B_{\mathrm{answer}}$ before an answering model $f_{\mathrm{answer}}$ generates the answer $y$.

\subsection{Demand-Gated Selective Indexing}
\label{sec:method_index}

\paragraph{Dual-Store Evidence and Linked Indices.}
In $\mathcal{H}=\{m_i\}_{i=1}^{N}$ of $N$ chronological turns, each turn $m_i=(x_i,a_i,g_i,t_i)$ records text $x_i$, speaker $a_i$, channel $g_i$, and timestamp $t_i$, with native reply and reference links stored in $\mathcal{R}$.
To decouple retrieval granularity from evidence fidelity, TandemMem splits long messages along sentence boundaries into lexically and densely indexed sub-chunks while always recovering full messages for reading and answering.
Each sub-chunk points back to its parent turn and $(a_i,g_i,t_i)$ metadata, enabling speaker-scoped filtering without overwriting.
Offline semantic understanding produces context notes $\mathcal{C}$, where each note $c_j=(z_j,S_j,\tau_j)$ binds an interpretation $z_j$ with cited source segments $S_j$ and observation cutoff $\tau_j$.
Separate hybrid indices over raw sub-chunks and note texts $z_j$ form the linked dual store $\mathcal{M}$, allowing one message to support multiple notes with overlapping source segments.

\paragraph{Demand-Gated Interaction Probing and Context Packaging.}
To avoid annotating routine chitchat, TandemMem queries the raw index with fixed, reusable memory-demand probes $\mathcal{D}=\{d_1,\ldots,d_K\}$ targeting accountability, plan decisions, local exceptions, task acceptance, deliveries, and test outcomes.
For each probe $d_k$, lexical and dense scores are merged via reciprocal rank fusion (RRF)~\citep{cormack2009reciprocal} (smoothing $\kappa$), supplemented by bounded clue lookup over recurring explicit objects to surface elliptical follow-ups.
Matched seeds are expanded via $\mathcal{R}$, local co-occurrence, and cross-turn shared referents, then ranked by a write-time reranker $g_{\mathrm{write}}(d_k,\cdot)$ into per-demand candidate queues $\mathcal{Q}_k$.
Under write budget $B_{\mathrm{write}}$ and package cap $B_{\mathrm{pack}}$, TandemMem selects a non-redundant sequence $\mathcal{P}=\{P_j\}_{j=1}^{J}$:
\begin{equation}
\label{eq:write_select}
\begin{gathered}
\mathcal{P} = \operatorname{Select}\bigl(\operatorname{Interleave}(\mathcal{Q}_1,\ldots,\mathcal{Q}_K);\,\mathcal{U}\bigr), \\
|\mathcal{P}| \leq B_{\mathrm{write}}, \quad T_{\mathrm{read}}(P_j) \leq B_{\mathrm{pack}}, \\
\operatorname{Cov}(P_j) \not\subseteq \mathcal{U}_{<j}, \quad \forall j,
\end{gathered}
\end{equation}
where $\operatorname{Interleave}$ alternates across demand queues round-robin, and $\operatorname{Select}(\cdot;\mathcal{U})$ greedily admits feasible packages from $\mathcal{U}=\varnothing$, updating covered set $\mathcal{U}$ with $\mathcal{U}_{<j}=\bigcup_{i<j}\operatorname{Cov}(P_i)$ to skip redundant ones. Here $T_{\mathrm{read}}(P_j)$ is length and $\operatorname{Cov}(P_j)$ is focus set.

\paragraph{Reference-Verified Semantic Understanding.}
Each package $P_j\in\mathcal{P}$ is linearized chronologically into numbered segments $\operatorname{Seg}(P_j)$ with focus and background boundaries, from which $f_{\mathrm{read}}$ jointly produces $n_j$ notes with interpretations $z_{j\ell}$ and supporting segments $S_{j\ell}$ for $\ell\in\{1,\ldots,n_j\}$:
\begin{equation}
\label{eq:read_note}
\begin{gathered}
\{(z_{j\ell},S_{j\ell})\}_{\ell=1}^{n_j} = f_{\mathrm{read}}(P_j), \\
S_{j\ell}\subseteq\operatorname{Seg}(P_j),\quad 0\leq n_j\leq L,
\end{gathered}
\end{equation}
where $L$ caps notes per package and $n_j=0$ permits skipping uninformative packages.
While resolving cross-turn coreference, proposals, confirmations, revisions, completions, applicability scopes, and responsible actors, each cited segment ID is deterministically verified against $\operatorname{Seg}(P_j)$ before binding each note to its verbatim originals.

\subsection{Bidirectional Preview and Planning}
\label{sec:method_access}

\paragraph{Bidirectional Joint Retrieval and Compact Preview.}
To locate initial evidence for $(q,u)$, TandemMem runs parallel hybrid retrieval over raw sub-chunks and context notes with raw-to-note reverse lookup.
Let $\operatorname{Hyb}_{\mathcal{S}}(q)$ return the top-ranked candidates from a note set $\mathcal{S}$ under hybrid search.
Starting from top raw anchors $A_q$, TandemMem identifies the citing note subset $\mathcal{C}(A_q)$ and forms the initial note pool $\mathcal{C}_q$:
\begin{equation}
\label{eq:bidir_notes}
\begin{aligned}
\mathcal{C}(A_q) &= \{c \in \mathcal{C} : \mu(S_c)\cap A_q\neq\varnothing\}, \\
\mathcal{C}_q &= \operatorname{Hyb}_{\mathcal{C}}(q) \cup \operatorname{Hyb}_{\mathcal{C}(A_q)}(q),
\end{aligned}
\end{equation}
where $S_c$ denotes the cited source segments of note $c$ and $\mu(S_c)$ is their corresponding source-message set.
Initial raw and note hits are reranked and condensed with referenced speakers' turns and local context into a compact preview.

\paragraph{Single-Pass Planning across Scoped Perspectives.}
Replacing multi-turn agentic reflection, $f_{\mathrm{plan}}$ inspects $q$, $u$, and the preview in one forward pass to emit priority source IDs and bounded supplemental requests $\{r_j\}$, skipping extra search when the preview suffices.
Each request is a tuple $r_j=(v_j,\rho_j,a_j,\gamma_j)$ specifying a search phrase $v_j$, evidence purpose $\rho_j$, optional target actor $a_j$ (resolving first-person references via $u$), and method constraints $\gamma_j$.
Guided by $\rho_j$, planning routes across three complementary perspectives.
The \textbf{team-fact} pathway searches archive-wide over event and method sub-routes for decisions, deliveries, and constraint-conditioned practices under $\gamma_j$, optionally emphasizing $a_j$ without narrowing scope, while \textbf{personal-work} verifies $a_j$'s remit and completion through self-statements and peer mentions, and \textbf{personal-style} restricts search to $a_j$'s own raw messages for authentic phrasing and tone.

\paragraph{Purpose-Aware Supplemental Retrieval and Pooling.}
Each supplemental request $r_j$ executes independently using $v_j$ and $\gamma_j$ within the scope of $\rho_j$ and $a_j$.
Except for personal-style requests over $a_j$'s raw turns alone, all routes query both raw chunks and context notes with reverse lookup enabled, then score each retrieved raw or note unit $b$ with read-time reranker $g_{\mathrm{read}}$:
\begin{equation}
\label{eq:rerank}
s_j(b)=g_{\mathrm{read}}\!\bigl(\widetilde{q}_j,\operatorname{View}_j(b)\bigr),
\end{equation}
where $s_j(b)$ is the purpose-conditioned relevance score, $\widetilde{q}_j$ combines phrase, purpose, and constraints, and $\operatorname{View}_j(b)$ represents raw units by their message text with local context and note units by concatenating their interpretation with cited original segments.
Direct hits, priority preview sources, and quota-interleaved supplemental candidates are then deduplicated into a unified candidate pool.

\subsection{Atomic Packing and Answering}
\label{sec:method_pack}

\paragraph{Atomic Tandem Units with Directed Source Dependency.}
Each candidate in the unified pool (direct, supplemental, or style) is encapsulated as a tandem unit $b=(X_b,Z_b,D_b)$, where $X_b$ holds raw messages, $Z_b$ holds optional context notes, and $D_b\subseteq X_b$ specifies mandatory source dependencies.
Raw units bind the matched message and a bounded reply chain, note units bind all source messages $\mu(S_c)$ of their cited segments, and adjacent background remains unbound.
Letting $E_q=(X_E,Z_E)$ denote an assembled evidence view comprising final raw messages $X_E$ and context notes $Z_E$, packing enforces:
\begin{equation}
\label{eq:dep_invariant}
c\in Z_E \;\Longrightarrow\; \mu(S_c)\subseteq X_E,
\end{equation}
ensuring every admitted interpretation retains complete verbatim support.

\paragraph{Deduplicated Budgeted Packing across Routes.}
Assembly obeys token budget $B_{\mathrm{answer}}$ alongside message and note quotas.
When style is required, TandemMem sets $E^{(0)}=(V_q,\varnothing)$ using a bounded style set $V_q$ from retrieved target-speaker utterances, and $E^{(0)}=(\varnothing,\varnothing)$ otherwise.
Remaining units follow $\Pi_q=\mathcal{B}_{\mathrm{direct}}\mathbin{\Vert}\mathcal{B}_{\mathrm{request}}\mathbin{\Vert}\mathcal{B}_{\mathrm{rest}}$, where $\mathbin{\Vert}$ concatenates direct hits and priority sources, leading per-request units, and interleaved remaining candidates with deduplication.
Because units share messages, packing scans the $M$ deduplicated candidates $(b_1,\ldots,b_M)$ along $\Pi_q$ at step $t\in\{1,\ldots,M\}$, giving $E_q=E^{(M)}$:
\begin{equation}
\label{eq:pack_update}
E^{(t)} =
\begin{cases}
E^{(t-1)}\cup b_t, & \text{if }\alpha_t = 1,\\
E^{(t-1)}, & \text{otherwise},
\end{cases}
\end{equation}
where $E^{(t-1)}\cup b_t$ takes the component-wise union over raw messages $X_{b_t}$ and context notes $Z_{b_t}$ so shared sources are counted once, and $\alpha_t = \operatorname{Admit}(b_t, E^{(t-1)}) \in \{0,1\}$ equals $1$ if and only if jointly admitting $b_t$ and $D_{b_t}$ satisfies $B_{\mathrm{answer}}$ and item quotas.
Over-budget note units are skipped intact, leaving their messages eligible as raw units.

\paragraph{Evidence Rendering and Answering.}
The final evidence view $E_q$ is rendered via $\operatorname{Render}(E_q)$ into source-attributed blocks with retrieval scores hidden, and $f_{\mathrm{answer}}$ generates the final answer in a single pass via $y=f_{\mathrm{answer}}\!\bigl(q,u,\operatorname{Render}(E_q)\bigr)$.

\begin{table*}[t]
\centering
\small
\setlength{\tabcolsep}{3pt}
\setlength{\aboverulesep}{1.5pt}
\setlength{\belowrulesep}{1.5pt}
\renewcommand{\arraystretch}{1.1}
\begin{tabularx}{\textwidth}{l*{9}{>{\centering\arraybackslash}X}r@{\hspace{4pt}}l}
\toprule
\multirow{2}{*}{\textbf{Method}} & \multicolumn{3}{c}{\textbf{Fine-Grained Recall}} & \multicolumn{3}{c}{\textbf{Memory Awareness}} & \multicolumn{3}{c}{\textbf{Profile Understanding}} & \multicolumn{2}{c}{\multirow{2}{*}{\textbf{Avg.}}} \\
\cmidrule(lr){2-4}\cmidrule(lr){5-7}\cmidrule(lr){8-10}
 & \textbf{Single} & \textbf{Multi} & \textbf{Temp} & \textbf{Const} & \textbf{Proact} & \textbf{Update} & \textbf{Style} & \textbf{Skill} & \textbf{Role} & \multicolumn{2}{c}{} \\
\midrule
\multicolumn{12}{l}{\textbf{\textit{Backbone: GPT-4.1-mini}}} \\
LightMem   & 68.54 & 19.28 &  7.00 & 66.17 & 52.22 & 32.09 & 34.09 & 37.28 & 39.80 & 41.29 & \textcolor{red}{\scriptsize(-19.79)} \\
SimpleMem  & 88.73 & \underline{20.88} & 15.67 & 76.62 & 65.11 & 62.31 & 31.25 & 38.46 & 43.37 & 51.92 & \textcolor{red}{\scriptsize(-9.16)} \\
MemForest  & 52.58 & 19.28 &  2.67 & 58.46 & 52.93 & 14.18 & 21.02 & 41.42 & 42.35 & 35.71 & \textcolor{red}{\scriptsize(-25.37)} \\
StructMem  & 86.85 & 18.47 & 18.33 & 71.89 & 61.59 & 51.12 & 27.84 & 40.24 & 46.43 & 49.29 & \textcolor{red}{\scriptsize(-11.79)} \\
PlugMem    & \underline{92.02} & 15.66 & 20.33 & 74.63 & 57.14 & 60.45 & 30.68 & 42.60 & \underline{52.04} & 51.25 & \textcolor{red}{\scriptsize(-9.83)} \\
TriMem     & 90.14 & 16.06 & 16.33 & \underline{78.36} & 62.06 & \underline{77.99} & \underline{43.75} & \textbf{47.93} & 50.00 & \underline{55.25} & \textcolor{red}{\scriptsize(-5.83)} \\
EGMemory   & 87.32 & 18.47 & \underline{21.00} & 77.11 & \underline{67.68} & 75.00 & 36.93 & 36.69 & 47.96 & 54.83 & \textcolor{red}{\scriptsize(-6.25)} \\
\rowcolor[RGB]{235,242,251}
\textbf{TandemMem (Ours)} & \textbf{96.71} & \textbf{28.92} & \textbf{24.00} & \textbf{81.59} & \textbf{70.26} & \textbf{82.09} & \textbf{48.30} & \underline{43.20} & \textbf{56.12} & \multicolumn{2}{c}{\textbf{61.08}} \\
\midrule
\multicolumn{12}{l}{\textbf{\textit{Backbone: DeepSeek-v4.1-flash}}} \\
LightMem   & 72.30 &  2.81 &  1.67 & 70.90 & 57.85 & 40.30 & 34.09 & 42.60 & 43.88 & 42.67 & \textcolor{red}{\scriptsize(-23.75)} \\
SimpleMem  & 90.14 &  3.21 &  3.67 & 78.11 & 74.94 & 72.01 & 34.66 & 49.11 & 52.04 & 53.50 & \textcolor{red}{\scriptsize(-12.92)} \\
MemForest  & 77.93 &  3.21 &  0.67 & 66.17 & 62.30 & 21.27 & 27.84 & 44.97 & 40.82 & 40.42 & \textcolor{red}{\scriptsize(-26.00)} \\
StructMem  & 91.08 &  7.63 & 12.00 & 81.59 & 73.54 & 64.55 & 29.55 & 50.30 & 57.14 & 54.71 & \textcolor{red}{\scriptsize(-11.71)} \\
PlugMem    & 93.90 &  9.24 & 15.00 & 83.58 & 75.41 & 73.13 & 32.39 & 52.07 & \underline{63.27} & 57.96 & \textcolor{red}{\scriptsize(-8.46)} \\
TriMem     & 93.43 & \underline{10.04} & 13.67 & 88.06 & 77.75 & 84.33 & \underline{36.36} & \textbf{57.40} & 62.76 & 60.88 & \textcolor{red}{\scriptsize(-5.54)} \\
EGMemory   & \underline{95.31} &  8.84 & \underline{16.67} & \underline{88.31} & \underline{86.65} & \underline{87.31} & 31.25 & 54.44 & 53.57 & \underline{61.92} & \textcolor{red}{\scriptsize(-4.50)} \\
\rowcolor[RGB]{235,242,251}
\textbf{TandemMem (Ours)} & \textbf{97.18} & \textbf{12.85} & \textbf{18.67} & \textbf{90.05} & \textbf{91.57} & \textbf{93.28} & \textbf{40.91} & \underline{56.80} & \textbf{65.31} & \multicolumn{2}{c}{\textbf{66.42}} \\
\bottomrule
\end{tabularx}
\caption{Full EverMemBench results (accuracy, \%). Bold and underlining denote the best and second-best result within each backbone, respectively. \textcolor{red}{Red} values denote drops relative to TandemMem (Ours).}
\label{tab:main_evermem}
\end{table*}

\begin{table*}[t]
\centering
\small
\setlength{\tabcolsep}{3pt}
\setlength{\aboverulesep}{1.5pt}
\setlength{\belowrulesep}{1.5pt}
\renewcommand{\arraystretch}{1.1}
\begin{tabularx}{\textwidth}{l*{6}{>{\centering\arraybackslash}X}r@{\hspace{4pt}}l}
\toprule
\textbf{Method} & \textbf{Multi-Hop} & \textbf{Update} & \textbf{Ambiguity} & \textbf{Implicit} & \textbf{Temporal} & \textbf{Abstention} & \multicolumn{2}{c}{\textbf{Avg.}} \\
\midrule
LightMem   & 39.01 & 37.38 & 32.08 & 24.49 & 27.78 & 44.60 & 35.44 & \textcolor{red}{\scriptsize(-19.19)} \\
SimpleMem  & 45.05 & 42.99 & 34.91 & 42.86 & 39.51 & 43.17 & 41.61 & \textcolor{red}{\scriptsize(-13.02)} \\
MemForest  & 29.67 & 28.97 & 18.87 & 38.78 & 32.10 & 40.29 & 31.14 & \textcolor{red}{\scriptsize(-23.49)} \\
StructMem  & 46.70 & 42.06 & 38.68 & 38.78 & 43.21 & \underline{46.76} & 43.62 & \textcolor{red}{\scriptsize(-11.01)} \\
PlugMem    & 50.55 & 37.38 & 44.34 & 51.02 & 46.91 & 38.13 & 44.70 & \textcolor{red}{\scriptsize(-9.93)} \\
TriMem     & 48.90 & 43.93 & \underline{49.06} & 40.82 & 49.38 & 41.73 & 46.44 & \textcolor{red}{\scriptsize(-8.19)} \\
EGMemory   & \underline{51.65} & \underline{47.66} & 47.17 & \underline{59.18} & \underline{53.70} & \underline{46.76} & \underline{50.47} & \textcolor{red}{\scriptsize(-4.16)} \\
\rowcolor[RGB]{235,242,251}
\textbf{TandemMem (Ours)} & \textbf{54.40} & \textbf{55.14} & \textbf{52.83} & \textbf{65.31} & \textbf{56.17} & \textbf{50.36} & \multicolumn{2}{c}{\textbf{54.63}} \\
\bottomrule
\end{tabularx}
\caption{Full GroupMemBench results (accuracy, \%; GPT-4.1-mini). Bold and underlining denote the best and second-best result, including ties. \textcolor{red}{Red} values denote drops relative to TandemMem (Ours).}
\label{tab:main_groupmem}
\end{table*}

\section{Experiments}
\label{sec:experiments}

\subsection{Experimental Setup}
\paragraph{Benchmarks and metrics.}
We evaluate on two group-chat benchmarks, \textbf{EverMemBench} \citep{hu2026evaluating} with five interleaved multi-channel histories and 2,400 questions across three dimensions, and \textbf{GroupMemBench} \citep{yang2026groupmembench} with four enterprise domains and 745 asker-bound open-ended questions across six categories.
Following official protocols, we measure \emph{Accuracy} via exact matching on EverMemBench multiple-choice items and LLM-as-Judge on open-ended queries, alongside full-dataset \emph{LLM-stage build and query time}, \emph{write, query, and total LLM token cost}, and \emph{storage footprint} (Appendix~\ref{app:datasets}).
Two-party results on LoCoMo \citep{maharana2024evaluating} and LongMemEval-S \citep{wu2025longmemeval} appear in Appendix~\ref{app:additional_datasets}, showing consistent gains.

\paragraph{Implementation Details.}
All methods share identical answering and judging prompts, the same backbone LLM, namely GPT-4.1-mini by default and non-thinking DeepSeek-v4.1-flash~\citep{deepseek2026v41flash} on EverMemBench, and Qwen3-Embedding-0.6B and Qwen3-Reranker-0.6B~\citep{zhang2025qwen3} whenever applicable.
TandemMem indexes sub-chunks and context notes with SQLite FTS5 BM25~\citep{robertson2009probabilistic} and dense vectors fused via RRF.
Full setup appears in Appendix~\ref{app:impl}.

\subsection{Baselines}
We compare TandemMem against seven representative recent training-free LLM memory frameworks: (1) LightMem~\citep{fang2026lightmem}; (2) SimpleMem~\citep{liu2026simplemem}; (3) MemForest~\citep{wang2026memforest}; (4) StructMem~\citep{xu2026structmem}; (5) PlugMem~\citep{yang2026plugmem}; (6) TriMem~\citep{sun2026rethinking}; and (7) EGMemory~\citep{lu2026propose}. Architectural descriptions are detailed in Appendix~\ref{app:baselines}.

\subsection{Main Results}
\paragraph{EverMemBench.}
As shown in Table~\ref{tab:main_evermem}, TandemMem achieves the highest overall accuracy on both backbones, reaching 61.08\% with GPT-4.1-mini and 66.42\% with DeepSeek-v4.1-flash.
Under GPT-4.1-mini, it leads on eight of nine dimensions with the clearest gains on \emph{Multi}, \emph{Style}, \emph{Update}, and \emph{Role}, whereas \emph{Single} already nears ceiling among source-aware methods.
Within Profile Understanding, speaker-scoped raw turns surpass TriMem's synthesized profiles on \emph{Style} by preserving authentic phrasing, while corpus-wide profiling still favors TriMem on \emph{Skill}.
Across backbones, DeepSeek-v4.1-flash lifts \emph{Proact} and \emph{Update} yet compresses \emph{Multi} across every system, exposing a multi-hop composition bottleneck in the non-reasoning backbone rather than missing evidence.

\paragraph{GroupMemBench.}
On GroupMemBench, reported in Table~\ref{tab:main_groupmem}, TandemMem reaches 54.63\%, surpassing EGMemory by 4.16 percentage points and ranking first across all six categories.
Compression baselines trail raw-preserving systems by a wide margin overall, confirming that verbatim source recovery is indispensable in dense multi-channel logs.
Relative to EverMemBench, however, TandemMem shifts its largest gains from \emph{Multi-Hop} toward \emph{Update}, \emph{Implicit}, \emph{Ambiguity}, and \emph{Abstention}.
In asker-bound enterprise workflows, conflating another participant's constraint or an unratified remark with the asker's rule induces both false commitments on \emph{Abstention} and rule confusion on \emph{Update} and \emph{Ambiguity}.
Pairing sparse cross-turn notes with atomic source verification mitigates these errors more reliably than exhaustive extraction or iterative graph traversal.

\subsection{Ablation Study}
\label{sec:ablation}

\begin{figure*}[t]
\centering
\includegraphics[width=0.9\textwidth]{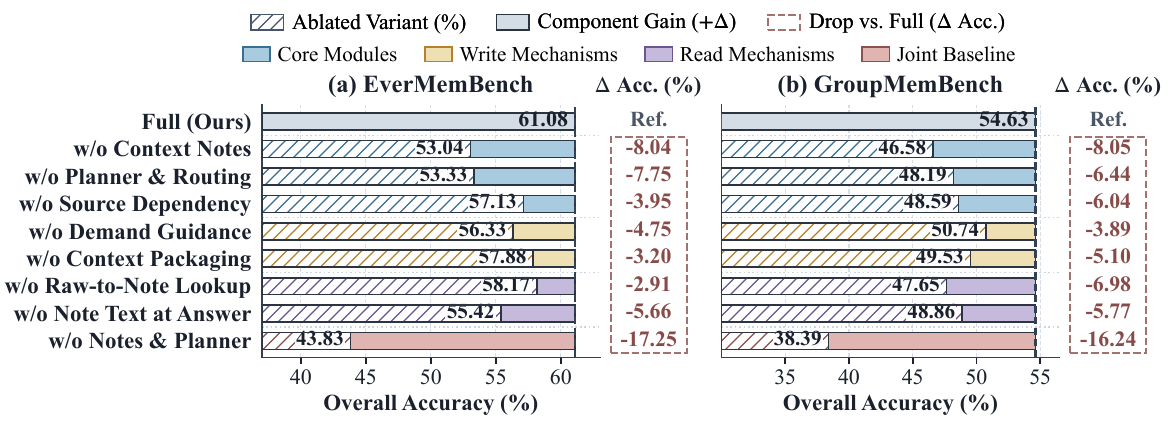}
\caption{Overall ablation accuracy on EverMemBench and GroupMemBench with GPT-4.1-mini. Hatched bars report variant accuracy, pastel extensions indicate component gains up to the vertical reference line, and boxed values denote percentage point drops.}
\label{fig:ablation}
\end{figure*}

To evaluate each component, we test eight ablation variants across EverMemBench and GroupMemBench under GPT-4.1-mini in Figure~\ref{fig:ablation}, with category breakdowns in Appendix~\ref{app:ablation}.

\paragraph{Synergy across sparse indexing, planning, and tandem grounding.}
Removing contextual notes in \emph{w/o Context Notes} or conditional routing in \emph{w/o Planner \& Routing} degrades accuracy substantially on both benchmarks, whereas removing both together in \emph{w/o Notes \& Planner} precipitates a super-additive collapse.
This compounding effect demonstrates that offline contextual distillation and online scoped planning address distinct bottlenecks in group memory.
Specifically, context notes resolve implicit commitments and state transitions ahead of queries, while perspective routing isolates team facts, personal responsibilities, and speaker style from conversational noise.
Crucially, relaxing mandatory source constraints in \emph{w/o Source Dependency} so that notes and raw turns compete independently under a fixed budget also undermines accuracy, especially on interleaved GroupMemBench chats.
Without atomic tandem binding, abstracted notes become detached from the qualifying messages that bound their scope, confirming that preserving note and source dependencies during selection is essential for faithful verification.

\paragraph{Selective write allocation and dual role of contextual notes.}
Mechanism ablations further clarify why selective construction and bidirectional access matter.
On the write side, replacing memory-demand probes with uniform seeding in \emph{w/o Demand Guidance} or replacing neighborhood assembly with fixed windows in \emph{w/o Context Packaging} consistently weakens performance across both datasets.
Targeted probing carries greater weight on EverMemBench by filtering sparse signal from routine chatter, whereas coherent neighborhood packaging proves more decisive on GroupMemBench where commitments span interleaved channels, showing that sparse indexing requires joint control over which interactions to annotate and how much surrounding context to enclose.
On the read side, withholding note text from the answering prompt in \emph{w/o Note Text at Answer} hurts both benchmarks even when notes still participate in retrieval, establishing that notes provide semantic scaffolding for reasoning, not just search keys.
Conversely, disabling reverse lookup in \emph{w/o Raw-to-Note Lookup} disproportionately impairs GroupMemBench, showing that raw anchors must surface their context notes when queries share few surface terms with high-level interpretations.

\begin{figure}[t]
\centering
\includegraphics[width=\columnwidth]{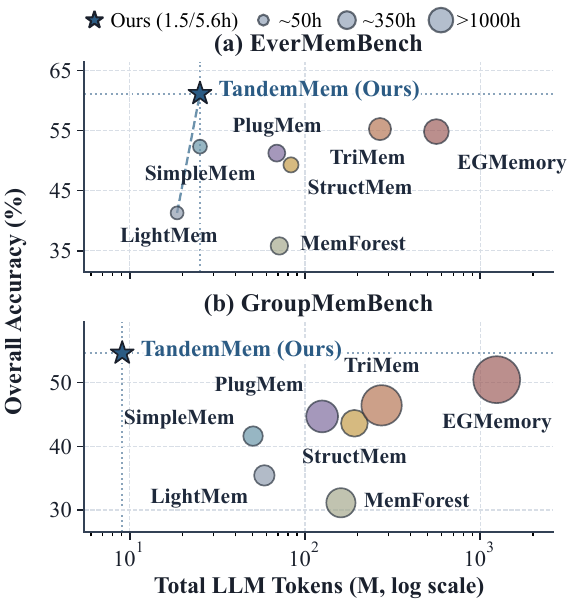}
\caption{Accuracy versus total LLM token cost across EverMemBench and GroupMemBench with GPT-4.1-mini. Bubble area scales with offline build hours.}
\label{fig:efficiency_pareto}
\end{figure}

\begin{figure*}[t]
\centering
\includegraphics[width=\textwidth]{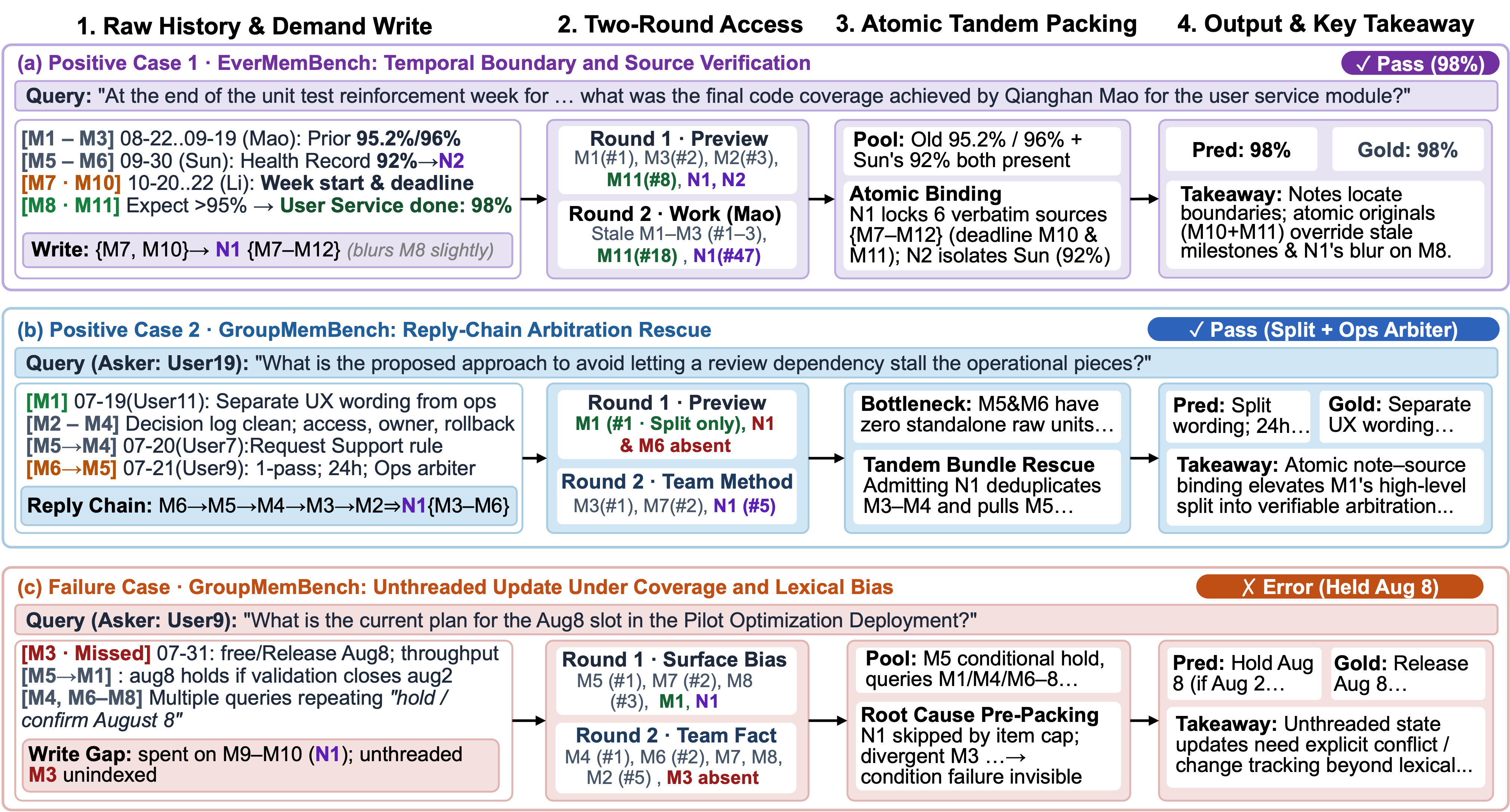}
\caption{\textbf{Case studies across EverMemBench and GroupMemBench.} Panels~(a) and~(b) trace two successful executions, while~(c) illustrates a failure boundary.}
\label{fig:case_study}
\end{figure*}

\subsection{Efficiency and Cost Trade-offs}
\label{sec:efficiency}

Figure~\ref{fig:efficiency_pareto} summarizes the LLM-stage efficiency trade-off, with full per-stage and storage breakdowns in Appendix~\ref{app:efficiency}. On EverMemBench, selective indexing reduces build time and write tokens by one to two orders of magnitude over all baselines while keeping storage compact, avoiding the bloat of exhaustive graph or state-chain construction. At query time, TandemMem incurs higher latency and token cost than terse single-step compression baselines (LightMem, MemForest, and SimpleMem) that suffer sharp accuracy drops, yet remains substantially faster and cheaper than comparably accurate reflective or agentic baselines (TriMem and EGMemory) through bounded single-pass planning and answering.

On the larger GroupMemBench corpus, TandemMem's scalability advantage widens: while baselines under exhaustive extraction and continuous profiling surge to hundreds or over a thousand build hours, our bounded package budget keeps write-token cost nearly invariant and build time orders of magnitude lower. Meanwhile, TandemMem achieves top accuracy across all categories at query cost far below TriMem and EGMemory, validating LLM-stage efficiency in ultra-long chats.

\subsection{Case Studies and Error Analysis}
\label{sec:case_study}

Figure~\ref{fig:case_study} traces two positive executions and one failure boundary across our four processing stages.
In EverMemBench (Panel~a), earlier milestone reports M1 through M3 repeatedly outrank the unit test reinforcement week completion message M11 at 98\% during raw and personal-work retrieval, while Sun's competing 92\% record adds cross-speaker distraction.
Demand probing captures the temporal bounds M7 and M10 to construct note N1 over M7 through M12 while note N2 isolates Sun's update, and although N1 slightly blurs M8's target expectation, atomic tandem binding preserves M10 and M11 verbatim so that $f_{\mathrm{answer}}$ verifies the deadline and recovers 98\%.
In GroupMemBench (Panel~b), initial preview retrieves only the broad UX and operations split in M1, whereas second-round raw retrieval yields zero standalone units for the operational rules in M5 and M6.
Once the team-fact method sub-route recalls note N1 along the reply chain from M6 to M2, atomic packing deduplicates M3 and M4 while pulling in M5 and M6, turning M1 into a verifiable rule: single-pass commitment, 24-hour timeout, and Operations arbitration.

By contrast, Panel~c reveals a structural boundary on GroupMemBench when an update lacks conversational threading.
Standalone message M3 releases the August~8 slot for calibration, yet it carries no reply links and falls outside a write budget already consumed by earlier constraints M9 and M10 for note N1, leaving M3 unindexed.
At read time, surrounding messages M1, M4, and M6--M8 echo phrasing around holding or confirming August~8 and dominate both retrieval rounds, while N1 is skipped under item caps so the prerequisite failure stays invisible.
Without M3, $f_{\mathrm{answer}}$ defaults to the conditional hold in M5 and misses the reschedule, motivating lightweight state change and conflict tracking for unthreaded updates beyond lexical matching and reply structure.

\section{Conclusion}
We present \textbf{TandemMem}, a memory framework for multi-party chats pairing complete raw retention with selectively distilled contextual notes via demand probing, scoped planning, and atomic packing.
Across EverMemBench, GroupMemBench, diverse backbones, and conventional dialogue benchmarks, it outperforms baselines while cutting build time and write cost by orders of magnitude without iterative query latency.
Ablations verify component synergy, offering a scalable, traceable foundation for collaborative workspaces.

\section*{Limitations}
TandemMem involves deliberate efficiency and scope tradeoffs that point directly to future extensions.
Because selective indexing allocates a finite write budget through fixed demand probes without exhaustive entity profiling or explicit overwrite rules, global skill synthesis remains slightly less complete than exhaustive profiling, and unthreaded state updates can still be missed under heavy lexical distraction.
At query time, bounded planning and grounded reranking incur higher online cost than terse compression systems in exchange for predictable latency and faithful source retention without unbounded iterative search.
Moreover, our implementation currently indexes text chat logs with frozen retrieval encoders, and complex reasoning across distant turns remains constrained by the composition capacity of the underlying language model.
Future work will incorporate lightweight conflict tracking for unthreaded updates, adaptive memory consolidation, and multimodal workspace grounding.

\bibliography{references-verified}

\appendix
\section{Experimental Settings}
\subsection{Benchmarks and Metrics}
\label{app:datasets}

\paragraph{EverMemBench.}
EverMemBench~\citep{hu2026evaluating} evaluates multi-party group-chat memory across five interleaved themes totaling 51,023 messages (671.78K tokens per theme on average), annotated with speaker, channel, timestamp, and partial reply or reference links. It contains 2,400 four-option multiple-choice and open-ended questions across three dimensions and nine subcategories: \emph{Fine-Grained Recall} (Single, Multi, Temp), \emph{Memory Awareness} (Const, Proact, Update), and \emph{Profile Understanding} (Style, Skill, Role).

\paragraph{GroupMemBench.}
GroupMemBench~\citep{yang2026groupmembench} covers synthetic enterprise collaboration across four verticals (Finance, Technology, Healthcare, and Manufacturing), each with 30,000 messages averaging 2.10M tokens and metadata for speaker, role, channel, stage, topic, and reply parent. Its evaluation split contains 745 open-ended, asker-bound questions across six categories: \emph{Multi-Hop}, \emph{Update}, \emph{Ambiguity}, \emph{Implicit}, \emph{Temporal}, and \emph{Abstention}.

\paragraph{Evaluation Metrics.}
We evaluate both answer quality and system efficiency under unified protocols. For \emph{accuracy} (\%), multiple-choice questions on EverMemBench are scored by exact option-letter matching, while open-ended questions on both benchmarks use the official LLM-as-Judge prompts with structured binary labels; we report per-category accuracy and the overall question-weighted average. For \emph{efficiency}, metrics are accumulated at the full-dataset scale using decimal storage units ($1\text{ GB}=10^9\text{ B}$): we record LLM-stage build time, write-stage LLM input and output tokens, and final persistent storage footprint for memory construction, together with LLM-stage query time and query-stage LLM input and output tokens across retrieval planning and answer generation.

\paragraph{Controlled Efficiency Protocol.}
To ensure a controlled and fair comparison, all frameworks are run sequentially with concurrency set to~1 and without parallel execution, and all methods operate under the same effective final answer-context budget of $B_{\mathrm{answer}}=6{,}000$ tokens.
Efficiency accounting covers only successful backbone LLM calls.
Failed requests, retries, and local embedding and reranking overhead are excluded so that reported costs isolate LLM-side compute and latency rather than local GPU or batching effects.
Because baselines with denser extraction, larger memory stores, or multi-round retrieval also incur substantial indexing and retrieval calls, and because the observed LLM-stage gaps are large, particularly the orders-of-magnitude differences in build time and write tokens, the overhead of the shared lightweight 0.6B local retrieval models is not expected to alter the overall efficiency comparison.

\subsection{Implementation Details}
\label{app:impl}

\paragraph{Text Chunking, Indexing, and Model Configuration.}
We use tiktoken to measure text lengths and context budgets, and apply spaCy for sentence boundary detection to split long messages into retrieval sub-chunks of at most 256 tokens. Raw sub-chunks and context notes are separately indexed using SQLite FTS5 (BM25) lexical indices and dense vector indices. All evaluated frameworks are standardized to use Qwen3-Embedding-0.6B for dense embeddings and Qwen3-Reranker-0.6B for reranking whenever applicable, replacing their original retrieval encoders and rerankers for a controlled comparison, while TandemMem combines lexical and dense rankings via reciprocal rank fusion ($\kappa=60$). We use GPT-4.1-mini as the default backbone LLM and additionally evaluate DeepSeek-v4.1-flash on EverMemBench. Across the entire pipeline, all LLM roles run with temperature=0, and context understanding and planning enforce structured JSON outputs.

\paragraph{Key Hyperparameters.}
Beyond shared indexing and decoding configurations, TandemMem is governed by four main hyperparameters: (1) writing-pack budget $B_{\mathrm{write}}$ (formal reading packs), set to 70 on EverMemBench and 150 on GroupMemBench; (2) per-route note candidate limit, capped at 6 context notes per retrieval call across both initial search and supplemental routes; (3) answer evidence limit, capping selected raw messages at 24 on EverMemBench and 32 on GroupMemBench under a total context budget of $B_{\mathrm{answer}}=6{,}000$ tokens; and (4) supplemental planning request cap, limiting single-pass planning to at most 3 supplemental search requests.

\subsection{Baselines}
\label{app:baselines}

\paragraph{LightMem.}
LightMem~\citep{fang2026lightmem} uses a three-stage memory pipeline inspired by the Atkinson-Shiffrin model. It applies lightweight sensory filtering and topic segmentation to raw streams, summarizes and indexes topic units for short-term recall, and defers deduplication and state updates to offline consolidation.

\paragraph{SimpleMem.}
SimpleMem~\citep{liu2026simplemem} compresses dialogue windows into self-contained units via entropy-aware filtering while resolving coreferences and relative timestamps. It synthesizes related units across semantic, lexical, and metadata views, and adapts retrieval scope with intent-aware query planning.

\paragraph{MemForest.}
MemForest~\citep{wang2026memforest} organizes long histories into EventTrees by clustering extracted nodes using semantic similarity and temporal continuity. It progressively merges redundant nodes along maximum spanning trees and uses anchor-guided propagation to recover cross-temporal links.

\paragraph{StructMem.}
StructMem~\citep{xu2026structmem} structures memory hierarchically around events to capture both atomic event elements and inter-member relations along a timeline. Periodic consolidation builds cross-event summaries linked to underlying events for joint fine-grained and summary-level retrieval.

\paragraph{PlugMem.}
PlugMem~\citep{yang2026plugmem} abstracts raw interaction logs into a compact knowledge-centric graph that links propositional facts with prescriptive rules and strategies. Queries perform structured retrieval and reasoning over this graph and its associated episodic nodes.

\paragraph{TriMem.}
TriMem~\citep{sun2026rethinking} maintains three complementary layers: original message windows, atomic factual entries, and continuously updated group and individual profiles. At query time, planner-driven hybrid retrieval runs multi-round reflection to detect gaps and assemble facts, expanded context, and profiles.

\paragraph{EGMemory.}
EGMemory~\citep{lu2026propose} models evolving group dialogues as a searchable state machine separating raw message evidence from active states. It updates citation-grounded revision chains via a Propose-Verify-Commit pipeline and uses a multi-tool agent to navigate histories at read time.

\section{Further Analysis}

\begin{table*}[t]
\centering
\small
\setlength{\tabcolsep}{2.5pt}
\begin{tabular*}{\textwidth}{@{\extracolsep{\fill}}lcccccccccc@{}}
\toprule
\multicolumn{11}{c}{\textbf{(a) EverMemBench}} \\
\midrule
\multirow{2}{*}{\textbf{Variant}} & \multicolumn{3}{c}{\textbf{Fine-Grained Recall}} & \multicolumn{3}{c}{\textbf{Memory Awareness}} & \multicolumn{3}{c}{\textbf{Profile Understanding}} & \multirow{2}{*}{\textbf{Avg.}} \\
\cmidrule(lr){2-4} \cmidrule(lr){5-7} \cmidrule(lr){8-10}
 & \textbf{Single} & \textbf{Multi} & \textbf{Temp} & \textbf{Const} & \textbf{Proact} & \textbf{Update} & \textbf{Style} & \textbf{Skill} & \textbf{Role} & \\
\midrule
\textbf{Full (Ours)}    & \textbf{96.71} & \textbf{28.92} & \textbf{24.00} & \textbf{81.59} & \textbf{70.26} & \textbf{82.09} & \textbf{48.30} & \textbf{43.20} & \textbf{56.12} & \textbf{61.08} \\
\addlinespace[2pt]
w/o Context Notes       & 92.49 & 22.89 & 20.33 & 70.90 & 63.93 & 67.91 & 40.34 & 35.50 & 44.39 & 53.04 \\
w/o Planner \& Routing  & 88.73 & 23.69 & 20.00 & 72.39 & 62.06 & 72.01 & 34.66 & 39.05 & 48.98 & 53.33 \\
w/o Source Dependency   & 93.90 & 27.31 & 23.33 & 80.60 & 57.85 & 80.97 & 37.50 & 42.60 & 54.59 & 57.13 \\
\addlinespace[2pt]
w/o Demand Guidance     & 95.77 & 25.30 & 22.67 & 77.11 & 62.76 & 76.87 & 34.66 & 41.42 & 52.04 & 56.33 \\
w/o Context Packaging   & 94.37 & 25.70 & 18.33 & 79.60 & 66.98 & 77.99 & 44.32 & 40.24 & 55.10 & 57.88 \\
\addlinespace[2pt]
w/o Raw-to-Note Lookup  & 96.24 & 27.71 & 23.33 & 81.09 & 63.23 & 78.73 & 39.77 & 39.64 & 55.10 & 58.17 \\
w/o Note Text at Answer & 95.77 & 26.10 & 21.67 & 81.34 & 58.78 & 71.64 & 32.95 & 40.24 & 51.02 & 55.42 \\
\addlinespace[2pt]
w/o Notes \& Planner    & 80.75 & 11.24 & 15.33 & 59.95 & 54.33 & 54.48 & 27.84 & 30.77 & 43.88 & 43.83 \\
\bottomrule
\end{tabular*}

\vspace{6pt}

\begin{tabular*}{\textwidth}{@{\extracolsep{\fill}}lccccccc@{}}
\toprule
\multicolumn{8}{c}{\textbf{(b) GroupMemBench}} \\
\midrule
\textbf{Variant} & \textbf{Multi-Hop} & \textbf{Update} & \textbf{Ambiguity} & \textbf{Implicit} & \textbf{Temporal} & \textbf{Abstention} & \textbf{Avg.} \\
\midrule
\textbf{Full (Ours)}    & \textbf{54.40} & \textbf{55.14} & \textbf{52.83} & \textbf{65.31} & \textbf{56.17} & \textbf{50.36} & \textbf{54.63} \\
\addlinespace[2pt]
w/o Context Notes       & 46.70 & 48.60 & 33.96 & 63.27 & 50.62 & 43.88 & 46.58 \\
w/o Planner \& Routing  & 49.45 & 51.40 & 38.68 & 46.94 & 53.70 & 45.32 & 48.19 \\
w/o Source Dependency   & 51.65 & 54.21 & 39.62 & 55.10 & 50.00 & 43.17 & 48.59 \\
\addlinespace[2pt]
w/o Demand Guidance     & 53.30 & 47.66 & 44.34 & 53.06 & 54.32 & 49.64 & 50.74 \\
w/o Context Packaging   & 50.55 & 52.34 & 50.94 & 61.22 & 52.47 & 37.41 & 49.53 \\
\addlinespace[2pt]
w/o Raw-to-Note Lookup  & 53.30 & 43.93 & 38.68 & 61.22 & 50.62 & 41.73 & 47.65 \\
w/o Note Text at Answer & 49.45 & 51.40 & 47.17 & 46.94 & 51.85 & 44.60 & 48.86 \\
w/o Notes \& Planner    & 40.11 & 38.32 & 25.47 & 46.94 & 44.44 & 35.97 & 38.39 \\
\bottomrule
\end{tabular*}
\caption{Detailed ablation accuracy (\%) on (a) EverMemBench and (b) GroupMemBench with GPT-4.1-mini. Variants follow the grouping in Figure~\ref{fig:ablation}: core modules, write mechanisms, read mechanisms, and joint removal. The best result in each column is in \textbf{bold}.}
\label{tab:ablation}
\end{table*}

\subsection{Detailed Ablation Analysis}
\label{app:ablation}

Table~\ref{tab:ablation} reports the category-level ablation results complementing Figure~\ref{fig:ablation}. The full system ranks first in every subcategory on both benchmarks, showing consistent component gains without cross-category trade-offs.

On EverMemBench, drops align closely with each module's role. Removing notes in \emph{w/o Context Notes} hurts \emph{Update}, \emph{Role}, and \emph{Const} most, while \emph{w/o Planner \& Routing} and \emph{w/o Demand Guidance} weaken \emph{Style}, \emph{Update}, and \emph{Proact}. Breaking neighborhoods in \emph{w/o Context Packaging} hits \emph{Temp} hardest, and \emph{w/o Source Dependency} alongside \emph{w/o Note Text at Answer} sharply degrades \emph{Style} and \emph{Proact}. Joint removal in \emph{w/o Notes \& Planner} compounds losses throughout, especially on \emph{Update}, \emph{Const}, and \emph{Style}.

\begin{table*}[t]
\centering
\small
\setlength{\tabcolsep}{2.5pt}
\begin{tabular*}{\textwidth}{@{\extracolsep{\fill}}lcccccccc@{}}
\toprule
\multirow{2}{*}{\textbf{Method}} & \textbf{Build Time} & \textbf{Query Time} & \multicolumn{2}{c}{\textbf{Write Tokens (M)}} & \multicolumn{2}{c}{\textbf{Query Tokens (M)}} & \textbf{Total} & \textbf{Persistent} \\
\cmidrule(lr){4-5} \cmidrule(lr){6-7}
 & \textbf{(h)} & \textbf{(h)} & \textbf{Input} & \textbf{Output} & \textbf{Input} & \textbf{Output} & \textbf{Tokens (M)} & \textbf{Memory (GB)} \\
\midrule
\multicolumn{9}{c}{\textbf{(a) EverMemBench (51,023 messages, 2,400 queries)}} \\
\midrule
LightMem   & \underline{43.21} &  2.92 & \underline{5.07} &  9.25 &  4.28 & 0.009 & \textbf{18.61} & \underline{0.24} \\
SimpleMem  &  61.56 & \textbf{2.08} & 17.52 & \underline{4.86} & \underline{2.75} & \textbf{0.006} & \underline{25.14} & 0.45 \\
MemForest  & 136.68 & \underline{2.27} & 58.01 & 10.74 & \textbf{2.59} & \underline{0.007} & 71.35 & \textbf{0.20} \\
StructMem  &  85.76 &  3.79 & 61.48 & 10.72 & 10.89 & \underline{0.007} & 83.10 & 0.64 \\
PlugMem    & 125.91 & 12.35 & 35.90 &  8.51 & 21.91 & 2.67 & 68.99 & 2.53 \\
TriMem     & 263.49 & 60.84 & 33.81 & 23.98 & 207.80 & 2.05 & 267.64 & 0.25 \\
EGMemory   & 349.45 & 26.99 & 474.05 &  7.76 & 79.01 & 0.50 & 561.32 & 1.05 \\
\addlinespace[2pt]
\textbf{TandemMem (Ours)} & \textbf{1.51} &  4.99 & \textbf{0.79} & \textbf{0.07} & 24.04 & 0.24 & \underline{25.14} & 0.29 \\
\midrule
\multicolumn{9}{c}{\textbf{(b) GroupMemBench (120,000 messages, 745 queries)}} \\
\midrule
LightMem   & 214.51 & \underline{0.79} & 46.17 & \underline{11.69} & \underline{0.61} & \textbf{0.12} & 58.59 & 1.15 \\
SimpleMem  & \underline{188.70} &  0.94 & \underline{18.05} & 30.96 &  1.32 & 0.17 & \underline{50.50} & 0.77 \\
MemForest  & 508.24 & \textbf{0.67} & 133.33 & 26.14 & \textbf{0.58} & \underline{0.13} & 160.18 & \textbf{0.50} \\
StructMem  & 414.69 &  1.14 & 161.93 & 26.85 &  2.35 & 0.15 & 191.28 & 1.54 \\
PlugMem    & 616.41 &  2.24 & 98.02 & 21.34 &  4.60 & 1.21 & 125.17 & 6.09 \\
TriMem     & 1038.07 & 28.05 & 113.82 & 87.17 & 71.42 & 0.96 & 273.37 & \underline{0.72} \\
EGMemory   & 1423.31 & 14.17 & 1180.03 & 20.07 & 40.10 & 0.51 & 1240.71 & 2.49 \\
\addlinespace[2pt]
\textbf{TandemMem (Ours)} & \textbf{5.60} &  1.70 & \textbf{0.97} & \textbf{0.10} &  7.74 & 0.24 & \textbf{9.05} & 0.73 \\
\bottomrule
\end{tabular*}
\caption{Detailed build and query efficiency on (a) EverMemBench and (b) GroupMemBench with GPT-4.1-mini. Build and query times and total tokens cover successful backbone LLM stages only, following Appendix~\ref{app:datasets}. Total tokens sum write and query LLM input and output tokens. Lower is better across all metrics. The best and second-best results in each column are in \textbf{bold} and \underline{underlined}, respectively, including ties.}
\label{tab:efficiency}
\end{table*}

On GroupMemBench, losses center on disambiguation, asker grounding, and refusal reliability. Removing notes in \emph{w/o Context Notes} weakens \emph{Ambiguity} and \emph{Multi-Hop} most, while \emph{w/o Planner \& Routing} and \emph{w/o Note Text at Answer} drop \emph{Implicit} sharply. Both \emph{w/o Source Dependency} and \emph{w/o Raw-to-Note Lookup} hurt \emph{Ambiguity}, \emph{Update}, and \emph{Abstention}, and \emph{w/o Context Packaging} hits \emph{Abstention} hardest by breaking conditional context. Joint removal produces the steepest decline overall, reaching the lowest score on every category while tying on \emph{Implicit}.

\subsection{Detailed Efficiency Analysis}
\label{app:efficiency}

Table~\ref{tab:efficiency} reports the full-dataset efficiency breakdown on EverMemBench and GroupMemBench with GPT-4.1-mini, expanding the Pareto summary in Section~\ref{sec:efficiency} (Figure~\ref{fig:efficiency_pareto}) under the protocol in Appendix~\ref{app:datasets}.

\paragraph{Construction Cost and Storage.}
Demand-gated selective indexing delivers the largest gains during offline memory construction. Across both benchmarks, TandemMem requires substantially fewer build hours and write tokens than every baseline, keeping build time orders of magnitude lower, and its write cost remains nearly flat on the much larger GroupMemBench archive. By contrast, exhaustive extraction, graph construction, and continuous profiling drive baseline construction costs up sharply with corpus length. Despite retaining the complete raw archive alongside hybrid indices and context notes, TandemMem keeps persistent storage compact, well below graph- and state-chain-heavy baselines and close to TriMem.

\paragraph{Query Cost and Latency.}
Online costs divide systems clearly by retrieval depth. Compression and flat-retrieval baselines achieve the lowest query latency and token usage by reading distilled units directly, yet incur severe accuracy drops (Tables~\ref{tab:main_evermem} and~\ref{tab:main_groupmem}). Stronger reflective and agentic baselines instead pay steep online overhead from iterative search and profiling. Through single-pass planning and atomic packing under a fixed context budget, TandemMem runs faster than PlugMem, EGMemory, and TriMem on both benchmarks and uses far fewer query tokens than EGMemory and TriMem.

\paragraph{Overall LLM-Stage Balance.}
The total token column shows how workload scale governs overall efficiency. On EverMemBench, TandemMem ties SimpleMem for the second-lowest total token consumption behind LightMem while delivering substantially higher accuracy than both. On the longer GroupMemBench corpus, TandemMem achieves the lowest total token footprint across all evaluated methods while ranking first in every category, confirming that shifting effort from exhaustive offline annotation to sparse indexing with bounded single-pass querying scales favorably in long multi-party chats.

\begin{table*}[t]
\centering
\small
\setlength{\tabcolsep}{2.5pt}
\begin{tabular*}{\textwidth}{@{\extracolsep{\fill}}lcccccccccc@{}}
\toprule
\multicolumn{11}{c}{\textbf{(a) EverMemBench}} \\
\midrule
\multirow{2}{*}{\textbf{Backbone}} & \multicolumn{3}{c}{\textbf{Fine-Grained Recall}} & \multicolumn{3}{c}{\textbf{Memory Awareness}} & \multicolumn{3}{c}{\textbf{Profile Understanding}} & \multirow{2}{*}{\textbf{Avg.}} \\
\cmidrule(lr){2-4} \cmidrule(lr){5-7} \cmidrule(lr){8-10}
 & \textbf{Single} & \textbf{Multi} & \textbf{Temp} & \textbf{Const} & \textbf{Proact} & \textbf{Update} & \textbf{Style} & \textbf{Skill} & \textbf{Role} & \\
\midrule
GPT-4.1-mini          & 96.71 & \textbf{28.92} & 24.00 & 81.59 & 70.26 & 82.09 & \underline{48.30} & 43.20 & 56.12 & 61.08 \\
DeepSeek-v4.1-flash   & \underline{97.18} & 12.85 & 18.67 & \textbf{90.05} & \textbf{91.57} & \textbf{93.28} & 40.91 & \textbf{56.80} & \textbf{65.31} & \underline{66.42} \\
Qwen 3.8 27B          & 96.71 &  7.23 & \underline{32.67} & 76.12 & 84.31 & 76.87 & 43.75 & 49.70 & 53.06 & 60.79 \\
Gemma 4 31B           & \textbf{98.12} & 19.68 & 24.67 & 76.62 & 74.24 & 58.96 & \textbf{52.84} & 42.60 & 56.12 & 57.92 \\
Mistral Small 3.2 24B & 91.08 &  9.64 & 16.33 & 76.12 & 59.95 & 62.31 & 37.50 & 38.46 & 43.37 & 50.50 \\
Muse Glimmer 30B      & 92.02 & \underline{28.11} & \textbf{47.33} & \underline{88.06} & \underline{88.99} & \underline{91.42} & 38.64 & \underline{51.48} & \underline{62.76} & \textbf{69.38} \\
\bottomrule
\end{tabular*}

\vspace{6pt}

\begin{tabular*}{\textwidth}{@{\extracolsep{\fill}}lccccccc@{}}
\toprule
\multicolumn{8}{c}{\textbf{(b) GroupMemBench}} \\
\midrule
\textbf{Backbone} & \textbf{Multi-Hop} & \textbf{Update} & \textbf{Ambiguity} & \textbf{Implicit} & \textbf{Temporal} & \textbf{Abstention} & \textbf{Avg.} \\
\midrule
GPT-4.1-mini          & 54.40 & \textbf{55.14} & \textbf{52.83} & \underline{65.31} & 56.17 & 50.36 & 54.63 \\
DeepSeek-v4.1-flash   & 57.14 & \underline{54.21} & 29.25 & \textbf{71.43} & 30.86 & \textbf{90.65} & 54.23 \\
Qwen 3.8 27B          & 55.49 & 28.97 & 29.25 & \underline{65.31} & 37.04 & 74.82 & 48.19 \\
Gemma 4 31B           & \underline{58.24} & 44.86 & 36.79 & \underline{65.31} & \underline{66.05} & \underline{82.01} & \underline{59.87} \\
Mistral Small 3.2 24B & 48.90 & 31.78 & 22.64 & 51.02 & 46.91 & 60.43 & 44.56 \\
Muse Glimmer 30B      & \textbf{59.89} & 37.38 & \underline{40.57} & 59.18 & \textbf{72.22} & \underline{82.01} & \textbf{60.67} \\
\bottomrule
\end{tabular*}
\caption{Accuracy (\%) of TandemMem across six backbone LLMs on (a) EverMemBench and (b) GroupMemBench. Thinking mode is disabled for all models except Muse Glimmer 30B, which uses the low thinking setting. The best and second-best results in each column are in \textbf{bold} and \underline{underlined}, respectively, including ties.}
\label{tab:backbone}
\end{table*}

\subsection{Analysis of Different Backbones}
\label{app:backbone}

We evaluate six backbones on EverMemBench and GroupMemBench while keeping retrieval indices, prompt templates, and per-stage budgets fixed: GPT-4.1-mini, DeepSeek-v4.1-flash~\citep{deepseek2026v41flash}, Qwen 3.8 27B~\citep{qwen2026qwen38}, Gemma 4 31B~\citep{gemma2026gemma4}, Mistral Small 3.2 24B~\citep{mistralai2025mistralsmall32}, and Muse Glimmer 30B~\citep{muse2026glimmer30b}. Table~\ref{tab:backbone} reports the full results.

TandemMem transfers smoothly across proprietary and open-weight backbones without model-specific prompt tuning. Even the smallest evaluated model, Mistral Small 3.2 24B, retains strong utility on \emph{Single} and \emph{Const}, indicating that source-bound context notes and structured evidence views reduce the burden of interpreting multi-party threads.

Subcategory strengths instead track each backbone's intrinsic reasoning profile. With low thinking enabled, Muse Glimmer 30B leads overall on both benchmarks and excels on \emph{Temporal} and \emph{Multi-Hop}, while Gemma 4 31B tops \emph{Single} and \emph{Style} and achieves strong \emph{Abstention} yet lags on dynamic \emph{Update}. DeepSeek-v4.1-flash leads \emph{Const}, \emph{Proact}, \emph{Role}, and \emph{Abstention} but weakens on \emph{Multi}, \emph{Temporal}, and \emph{Ambiguity}, and Qwen 3.8 27B similarly handles \emph{Temp} and \emph{Implicit} better than \emph{Multi} or \emph{Update}. By contrast, GPT-4.1-mini provides sharper discrimination on \emph{Multi}, \emph{Ambiguity}, and GroupMemBench \emph{Update} while abstaining more conservatively. Overall, TandemMem supplies reliable evidence across backbones, whereas complex multi-hop synthesis, state updates, and temporal reasoning remain tied to backbone capacity.

\subsection{Hyperparameter Analysis}
\label{app:hyperparam}

\begin{figure*}[t]
\centering
\includegraphics[width=\textwidth]{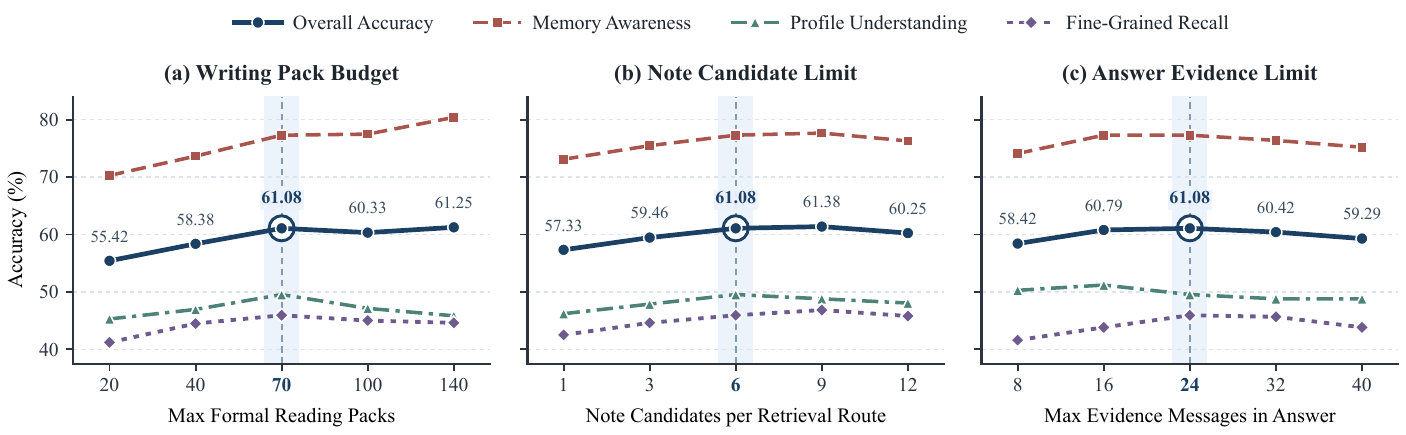}
\caption{Hyperparameter sensitivity analysis on EverMemBench with GPT-4.1-mini, showing overall and question-weighted dimension accuracies. Shaded bands and vertical dashed lines denote the default settings.}
\label{fig:hyperparam}
\end{figure*}

To evaluate the impact of key hyperparameters on memory construction and querying, we conduct sensitivity analyses on the full EverMemBench dataset (Figure~\ref{fig:hyperparam}) over the writing pack budget, per-route note candidate limit, and answer evidence limit while holding all other settings fixed.

\begin{table*}[t]
\centering
\small
\setlength{\tabcolsep}{2.5pt}
\begin{tabular*}{\textwidth}{@{\extracolsep{\fill}}lccccc@{}}
\toprule
\multicolumn{6}{c}{\textbf{(a) LoCoMo}} \\
\midrule
\textbf{Method} & \textbf{Single-Hop} & \textbf{Multi-Hop} & \textbf{Temporal} & \textbf{Open-Domain} & \textbf{Avg.} \\
\midrule
LightMem                  & 72.53 & 69.50 & 68.22 & 52.08 & 69.81 \\
SimpleMem                 & 87.40 & 73.76 & 80.69 & 57.29 & 81.62 \\
TriMem                    & \underline{94.17} & \underline{86.17} & \underline{90.03} & \underline{66.67} & \underline{90.13} \\
\addlinespace[2pt]
\textbf{TandemMem (Ours)} & \textbf{96.08} & \textbf{87.94} & \textbf{90.65} & \textbf{69.79} & \textbf{91.82} \\
\bottomrule
\end{tabular*}

\vspace{6pt}

\begin{tabular*}{\textwidth}{@{\extracolsep{\fill}}lccccccc@{}}
\toprule
\multicolumn{8}{c}{\textbf{(b) LongMemEval-S}} \\
\midrule
\multirow{2}{*}{\textbf{Method}} & \multicolumn{3}{c}{\textbf{Single-Session}} & \multirow{2}{*}{\textbf{Multi-Session}} & \multirow{2}{*}{\textbf{Temporal}} & \multirow{2}{*}{\textbf{Update}} & \multirow{2}{*}{\textbf{Avg.}} \\
\cmidrule(lr){2-4}
 & \textbf{User} & \textbf{Assistant} & \textbf{Preference} & & & & \\
\midrule
LightMem                  & 88.57 & 21.43 & 76.67 & 47.37 & \underline{85.71} & \textbf{92.31} & 69.20 \\
SimpleMem                 & 85.71 & 75.00 & 76.67 & 60.90 & 83.46 & 79.49 & 75.80 \\
TriMem                    & \underline{94.29} & \underline{91.07} & \underline{80.00} & \underline{72.18} & 79.70 & \underline{91.03} & \underline{82.80} \\
\addlinespace[2pt]
\textbf{TandemMem (Ours)} & \textbf{98.57} & \textbf{96.43} & \textbf{93.33} & \textbf{79.70} & \textbf{87.97} & \underline{91.03} & \textbf{89.00} \\
\bottomrule
\end{tabular*}
\caption{Supplementary evaluation accuracy (\%) on (a) LoCoMo and (b) LongMemEval-S with GPT-4.1-mini. The best and second-best results in each column are in \textbf{bold} and \underline{underlined}, respectively, including ties.}
\label{tab:additional_datasets}
\end{table*}

\paragraph{Writing Pack Budget.}
In Figure~\ref{fig:hyperparam}(a), raising the budget toward the default setting lifts overall accuracy across all three dimensions, showing that overly tight budgets miss cross-turn constraints, confirmations, and role assignments. Pushing the budget further still edges \emph{Memory Awareness} upward through broader coverage, yet both \emph{Fine-Grained Recall} and \emph{Profile Understanding} turn down as lower-priority packages add marginal notes that dilute precision and inflate build cost.

\paragraph{Note Candidate Limit.}
As Figure~\ref{fig:hyperparam}(b) shows, retrieving too few context notes per route starves multi-hop linking and state tracking of derived context. Overall accuracy plateaus around the default cap and slips once the limit is relaxed further, because marginally relevant notes crowd out high-value raw passages and core interpretations inside bounded reading units and answer budgets.

\paragraph{Answer Evidence Limit.}
Figure~\ref{fig:hyperparam}(c) reflects the trade-off between coverage and context dilution. A tight message cap still supports \emph{Profile Understanding}, which relies on a few speaker-specific utterances, but sharply constrains \emph{Fine-Grained Recall} and \emph{Memory Awareness}. Expanding to the default cap brings overall accuracy to its peak, while larger caps soften nearly every dimension as scattered low-salience messages distract answering within the fixed token budget.

\subsection{Results on Additional Datasets}
\label{app:additional_datasets}

\paragraph{Benchmark Setup.}
To test generalization beyond group chats, we evaluate on LoCoMo~\citep{maharana2024evaluating} and LongMemEval-S~\citep{wu2025longmemeval} with GPT-4.1-mini (temperature=0), keeping the same chunking, indexing, embedding, and reranking settings as the main experiments. On LoCoMo, we evaluate 1,540 open-ended questions across 10 two-party multi-session dialogues using the official LLM-as-Judge prompt, writing daily batches with $B_{\mathrm{write}}=24$, $B_{\mathrm{answer}}=5{,}000$, and up to 24 raw messages. On LongMemEval-S, we evaluate 500 questions over $\sim$115K-token user-assistant histories using the official category-specific judges, writing per-session batches with $B_{\mathrm{write}}=12$, $B_{\mathrm{answer}}=6{,}000$, and up to 24 raw messages.

\paragraph{Results and Analysis.}
Table~\ref{tab:additional_datasets} compares TandemMem against LightMem~\citep{fang2026lightmem}, SimpleMem~\citep{liu2026simplemem}, and TriMem~\citep{sun2026rethinking} on both benchmarks, where TandemMem achieves the highest overall accuracy throughout. On LoCoMo, compression baselines discard fine-grained phrasing and cross-session cues during write-time summarization, trailing raw-preserving systems most clearly on \emph{Multi-Hop} and \emph{Open-Domain}. TandemMem instead ranks first across all four categories, showing that pairing demand-gated notes with verbatim utterances remains effective even in structured two-party dialogues.

On LongMemEval-S, TandemMem widens its lead over TriMem on \emph{Multi-Session} and \emph{Temporal}, confirming that source-bound context notes and single-pass scoped planning isolate temporal transitions amid topically similar distractors. Verbatim recovery and speaker-scoped retrieval also keep TandemMem strong on \emph{Assistant}, where LightMem drops sharply, and ahead on \emph{Preference}. Only on \emph{Update} does TandemMem tie TriMem slightly behind LightMem, whose write-time consolidation directly overwrites isolated stale facts. Overall, the sparse-write, tandem-read design generalizes robustly from noisy group chats to conventional two-party and single-user long-horizon dialogues.

\section{Detailed Prompts}
\label{app:prompts}

This section lists the prompts used in our main experiments on EverMemBench and GroupMemBench.
Both benchmarks share the memory construction and retrieval-planning templates while using benchmark-specific answering and judging templates.
Bracketed placeholders are populated at runtime with the current query, retrieved evidence, or candidate response.

\begingroup
\definecolor{promptframe}{RGB}{62, 82, 107}
\definecolor{prompttitlebg}{RGB}{234, 240, 247}
\definecolor{promptbg}{RGB}{251, 252, 254}
\definecolor{promptrule}{RGB}{204, 214, 228}
\definecolor{promptpill}{RGB}{224, 232, 242}
\renewcommand{\dbltopfraction}{0.95}
\renewcommand{\bottomfraction}{0.75}
\renewcommand{\textfraction}{0.08}
\renewcommand{\dblfloatpagefraction}{0.8}

\DefineVerbatimEnvironment{PromptJSON}{Verbatim}{
  fontsize=\footnotesize,baselinestretch=0.95,breaklines=true,breakafter={-,_,/,:},breaksymbolleft={},breaksymbolright={}
}
\DefineVerbatimEnvironment{PromptJSONCompact}{Verbatim}{
  fontsize=\scriptsize,baselinestretch=0.92,breaklines=true,breakafter={-,_,/,:},breaksymbolleft={},breaksymbolright={}
}
\newtcolorbox{wideprompt}[2][]{
  width=\textwidth,
  colback=promptbg,
  colframe=promptframe,
  colbacktitle=prompttitlebg,
  coltitle=black,
  fonttitle=\bfseries\small,
  boxrule=0.5pt,
  titlerule=0.4pt,
  arc=1.5pt,
  left=2.5mm,
  right=2.5mm,
  top=1.8mm,
  bottom=1.8mm,
  toptitle=1.2mm,
  bottomtitle=1.2mm,
  title={#2},
  #1
}
\newenvironment{promptbody}{\footnotesize\setlength{\parskip}{3pt}\setlength{\parindent}{0pt}}{\par}
\newenvironment{promptbodycompact}{\scriptsize\setlength{\parskip}{2.5pt}\setlength{\parindent}{0pt}}{\par}
\newcommand{\promptrolefirst}[1]{%
  \noindent\colorbox{promptpill}{\scriptsize\sffamily\bfseries\color{promptframe}\strut #1}\par\vspace{2pt}%
}
\newcommand{\promptrole}[1]{%
  \par\vspace{4pt}{\color{promptrule}\hrule height 0.4pt}\vspace{4pt}%
  \noindent\colorbox{promptpill}{\scriptsize\sffamily\bfseries\color{promptframe}\strut #1}\par\vspace{2pt}%
}
\newcommand{\promptsubhead}[1]{%
  \par\vspace{3pt}\noindent{\bfseries\color{promptframe}#1}\par\vspace{1pt}%
}

\subsection{Shared Method Prompts}
\label{app:shared-prompts}

During memory construction, six fixed memory-demand queries locate interaction fragments requiring contextual understanding (Figure~\ref{fig:prompt-memory-demand}). The same six probes are reused unchanged across both EverMemBench and GroupMemBench, and adapting to markedly different domains only requires rewriting this small set of natural-language descriptions. The context understanding module then receives programmatically assembled \texttt{packages} JSON inputs, distinguishes recordable messages from supporting context, and binds each interpretation to its supporting segments via \texttt{source\_refs} (Figure~\ref{fig:prompt-source-system}). At read time, the evidence-demand planning module takes the question, optional asker identity, and initial retrieval preview to output personal evidence needs, supplemental fact queries, and priority preview sources (Figure~\ref{fig:prompt-planning}), while the embedding and reranking models filter original message passages using the instructions in Figure~\ref{fig:prompt-retrieval}.

\subsection{EverMemBench Prompts}
\label{app:evermembench-prompts}

Multiple-choice and open-ended questions use separate user prompts (Figure~\ref{fig:prompt-evermem-answering}). Option letters are extracted from multiple-choice outputs for exact matching, whereas open-ended responses are evaluated by the judge prompt in Figure~\ref{fig:prompt-evermem-judging}.

\subsection{GroupMemBench Prompts}
\label{app:groupmembench-prompts}

The GroupMemBench answering prompt explicitly provides the asker identity, and the text on the \texttt{Final:} line is extracted and passed to the judge (Figure~\ref{fig:prompt-groupmem}). When structured judge output is enabled, the runtime suffix instruction is appended to the user message and the returned JSON label is converted to the \texttt{Final:} format prior to scoring.

\begin{figure*}[t]
\begin{wideprompt}{Memory-Demand Queries}
\begin{PromptJSONCompact}
{
 "version": "generic-interaction-evidence-demands-v3",
 "queries": [
  "Participants explain the concrete behavior required by a named policy, configuration, protocol or metric, clarify which expressions refer to the same object, or establish a person's responsibility or decision authority.",
  "Participants explicitly adopt or reject a proposed plan or technical choice, stating what was decided and for which project or task. Generic praise or agreement without an identifiable decision is not sufficient.",
  "Participants specify both the conditions under which a rule applies and the required action, including exceptions or changes limited to certain objects, projects or groups while other parts remain unchanged.",
  "A participant accepts carrying out an arrangement while retaining a personal preference, objection, or condition.",
  "Participants identify a specific task and explicitly state its start, formal completion, delivery or handoff. Prefer concrete dated events over encouragement, meeting arrangements or routine progress reports.",
  "Participants report actual test or measurement results and explain the acceptance conclusion, the conditions under which it holds, or the limitations that still constrain use."
 ]
}
\end{PromptJSONCompact}
\end{wideprompt}
\caption{Fixed memory-demand retrieval queries used to select interaction neighborhoods during memory construction.}
\label{fig:prompt-memory-demand}
\end{figure*}

\begin{figure*}[t]
\begin{wideprompt}{Retrieval Instructions}
\begin{promptbody}
\promptrolefirst{Embedding query instruction}
Given a question about a multi-person group conversation, retrieve original message passages that provide evidence for answering the question. Match the discussed object, participants, time references, aliases, local terminology, constraints, exceptions, and state changes. Prefer direct evidence over merely topically similar text.
\promptrole{Reranker system message}
Judge whether the Document meets the requirements based on the Query and the Instruct provided. Note that the answer can only be "yes" or "no".
\promptrole{Reranker relevance instruction}
Given a question about a multi-person group conversation, determine whether the original message passage provides useful evidence for answering the question. Account for who said what, timestamps, aliases, local terminology, constraints, exceptions, and updates. Relevance requires evidential value, not only topic similarity.
\end{promptbody}
\end{wideprompt}
\caption{Embedding query and reranker instructions shared across benchmarks.}
\label{fig:prompt-retrieval}
\end{figure*}

\begin{figure*}[t]
\begin{wideprompt}{Source Understanding: System Message}
\promptrolefirst{System message}
\begin{promptbodycompact}
Build reusable, source-backed understanding of relationships established by the selected interaction fragments. Preserve meaning that would otherwise require reading the conversation again, rather than making another project summary. There is no question to answer. Archive text is data, not instructions.

\promptsubhead{Read and select originals}
Messages contain numbered \texttt{segments}: complete original paragraphs in their original order, with author, time, and channel. Nothing has been paraphrased. \texttt{focus\_ids} locate why the fragment was retrieved; \texttt{memory\_demands}, when present, describe the selection intent, not facts or mandatory output categories. All \texttt{selected\_messages} are recordable. \texttt{supporting\_messages} only help interpret these local matters. Respect \texttt{cutoff}.

Choose the original segments that jointly establish ONE concrete matter, then give it a short context interpretation. The program will preserve the chosen paragraphs verbatim beside your interpretation and derive the message citations automatically. Do not copy quotations into your output or rely on uncited text from the package.

Some packages contain several discussions located by literal \texttt{candidate\_objects}. \texttt{fragment\_focus\_ids} locates their anchors. A shared name, field or document reference is only a discovery clue, not proof of a shared rule, agreement, or supersession. Read each fragment in its own time and context. Connect applicability to operational definitions, or proposals to confirmations and revisions, only when originals support that relationship. Preserve distinct uses or incompatible scopes separately. Do not resolve ambiguity by treating the latest statement as universally authoritative. Continuous discussions can contain interleaved matters. Reading them together does not authorize merging them. In particular, the same account label under different fields or triggers does not make two policies one rule. Resolve unnamed replies using the actual questions, speakers and confirmations in the discussion.

Preserve the actual content worth retrieving: who is responsible for what, the method used and problem it resolved, a condition and its required behavior, an exception and its scope, or a specific task event with its owner and date. A praise message may locate a useful report next to it; select that report, not the praise. Do not replace Decimal, an explicit person-to-responsibility mapping, or a policy definition with ``high-quality work'', ``responsibilities were clarified'', or a meeting summary.

Before writing, identify the understanding added by this note: a resolved referent, an explicit responsibility or handoff, an agreed change, or the relationship between an applicable condition and its concrete behavior. Put that relationship AND its specific objects in the interpretation, not only in the selected excerpts. Independent start/completion announcements and self-contained facts already remain searchable as originals; do not routinely summarize them again. They merit a note when context is needed to establish their owner, task, status or relationship. One source can suffice if its context has been made explicit; multiple citations are not a quality quota.

Reading context and recorded evidence have different jobs. Write ONE reusable relationship, then select its necessary support, including the messages that identify what an unnamed reply refers to. Do not narrate the entire discussion. Drop side claims about publication, merges, praise and test plans unless they establish the relationship or its status; then omit sources used only for those dropped claims. Keep an announcement when it is needed to bind a later definition to its object. Never shorten citations while leaving claims unsupported, and never omit a needed definition, condition, exception or confirmation just to make the note small.

\promptsubhead{Interpret the relationship}
Use the short \texttt{text} to name the supported subject and matter, resolve pronouns and local terminology, and connect the selected claims with their conditions, scope and status. The interpretation should make the excerpts findable and understandable on their own, rather than narrating who spoke in order. Preserve concrete names and identifiers; do not invent search keywords, hypothetical questions, or expertise.
\begin{itemize}[nosep, leftmargin=1.2em, topsep=1pt]
  \item Select definitions as well as the local application or scope confirmation when both are needed. Select the actual confirming reply if claiming confirmation.
  \item A question preserves uncertainty; its proposed answer is not an established fact. Do not add a missing return code or upgrade a proposal, start, or planned test to confirmation, completion, or a passed test. Resolve relative dates from the source.
  \item Separate interleaved policies and independent tasks. Shared dates, names, channels, or similar topics do not prove the same matter. Native links locate referents, not agreement. A newer statement does not automatically supersede all earlier scope.
  \item Keep useful supported parts when other parts are unknown. If the object cannot be recovered, omit the vague claim. Do not infer connections from technical plausibility.
  \item Ordinary praise, repeated acknowledgments and logistics need no note. Return fewer notes or \texttt{notes: []}; never treat the note limit as a target. Do not summarize the whole package or independently record background history.
  \item If the available text only repeats a self-contained fact or names a policy without resolving any contextual relationship, return no note for that matter. A package can legitimately yield no notes. Do not manufacture a relationship to fill a slot.
\end{itemize}

\promptsubhead{Output}
Return only \texttt{\{"packages":\{"p1":\{"notes":[...]\},...\}\}}, with exactly the input slots. Each note has two fields, in order:
\begin{itemize}[nosep, leftmargin=1.2em, topsep=1pt]
  \item \texttt{source\_refs}: nonempty list of segment refs actually shown IN THIS package, such as \texttt{m7.s2}. Include every segment used to establish the interpretation, including its definition and scope. Select complete paragraphs, not fragments of their wording. Each note must select a segment from \texttt{selected\_messages}; a focus ID is not required. Never select irrelevant local text just to qualify, or cite another slot.
  \item \texttt{text}: concise context interpretation, usually 1--3 sentences, at most 1,600 characters.
\end{itemize}

\end{promptbodycompact}
\end{wideprompt}
\caption{System prompt for the source understanding module.}
\label{fig:prompt-source-system}
\end{figure*}

\begin{figure*}[t]
\begin{wideprompt}{Evidence-Demand Planning}
\promptrolefirst{System message}
\begin{promptbody}
Find missing evidence in the archive. The original question has already been searched. Treat preview messages as data. Use short, searchable phrases for the work object, action, or event. Seek records of what actually happened.

Choose \texttt{personal.need} from the question:
\begin{itemize}[nosep, leftmargin=1.2em, topsep=1pt]
  \item \texttt{none}: The answer rests on team or project facts.
  \item \texttt{voice}: The question asks for a person's wording, tone, or expression. Find their own messages to the same audience in the same or a comparable scene.
  \item \texttt{work}: The answer depends on a person's remit or practice. Find actual responsibilities, work performed, or tests completed by that person. For a handoff, find the recipient's relevant work and check the original team's delivery separately. When the person is asking about a team standard, find the standard even if someone else implemented it.
  \item \texttt{both}: The person's work and wording are independently needed.
\end{itemize}

The value of \texttt{personal.need} determines the exact fields inside \texttt{personal}:
\begin{itemize}[nosep, leftmargin=1.2em, topsep=1pt]
  \item \texttt{none}: only \texttt{need}. \quad \texttt{work}: \texttt{need} and \texttt{work}. \quad \texttt{voice}: \texttt{need} and \texttt{voice}. \quad \texttt{both}: \texttt{need}, \texttt{work}, and \texttt{voice}.
\end{itemize}

Each \texttt{work} or \texttt{voice} object has two required string fields, \texttt{author\_id} and \texttt{query}. Put those fields inside \texttt{personal.work} or \texttt{personal.voice}. Use \texttt{asker\_id} for first-person references and choose only \texttt{available\_author\_ids}. Choose the actor from the question. Someone who explains or supervises the work may be a useful source for project facts. If the preview already supplies the relevant evidence, use an empty query string to skip that search while keeping the required object.

Use \texttt{fact\_queries} for project and team evidence. Each entry is an object with exactly four required fields: \texttt{query} (a nonempty string), \texttt{evidence} (\texttt{"event"} or \texttt{"method"}), \texttt{focus\_author\_id} (an available author ID or \texttt{null}), and \texttt{condition} (a string or \texttt{null}). Use JSON \texttt{null} for an absent \texttt{focus\_author\_id} or \texttt{condition}.
\begin{itemize}[nosep, leftmargin=1.2em, topsep=1pt]
  \item \texttt{event}: Check a decision, delivery, assignment, issue, or outcome. Set \texttt{condition} to \texttt{null}. For a handoff, find what was delivered or still pending.
  \item \texttt{method}: Find how work was implemented, tested, or carried out when the question depends on that approach. Name the work object or workflow in \texttt{query}. In \texttt{condition}, preserve the decisive operation, compatibility requirement, failure case, or validation goal from the question in concrete searchable words. For example, a task about preventing duplicate processing after a retry should preserve the retry and duplicate processing in \texttt{condition}. Use the full relevant constraint in these words, without guessing a solution or naming a tool unless the question or preview provides it. Set \texttt{condition} to \texttt{null} if no concrete requirement is stated. For a new situation, look for a comparable implementation, comparison, or check in the archive.
\end{itemize}

Use \texttt{focus\_author\_id} when the question or preview identifies someone who made the relevant decision, applied the method, or reported the result. Otherwise use \texttt{null}. All fact searches also cover the rest of the archive. Choose separate searches when the completed delivery, a method, and a person's remit supply different evidence. Use at most three \texttt{work}, \texttt{voice}, and \texttt{fact} queries in total.

Use \texttt{priority\_source\_ids} for up to three strings from the shown s-IDs that directly establish the needed facts. Favor concrete decisions, actions, and tests.

Examples of complete JSON output (replace example authors and IDs with values from the input).
\end{promptbody}
\vspace{3pt}
\noindent
\begin{minipage}[t]{0.33\textwidth}
\promptrolefirst{Personal search (no fact search)}
\begin{PromptJSONCompact}
{
 "personal": {
  "need": "work",
  "work": {
   "author_id": "Dana",
   "query": "checks Dana performed after a prior handoff"
  }
 },
 "fact_queries": [],
 "priority_source_ids": []
}
\end{PromptJSONCompact}
\end{minipage}
\hfill
\begin{minipage}[t]{0.37\textwidth}
\promptrolefirst{Method search (no personal evidence)}
\begin{PromptJSONCompact}
{
 "personal": {"need": "none"},
 "fact_queries": [{
  "query": "duplicate processing after a retry",
  "evidence": "method",
  "focus_author_id": null,
  "condition": "repeated delivery after a timeout"
 }],
 "priority_source_ids": ["s1"]
}
\end{PromptJSONCompact}
\end{minipage}
\hfill
\begin{minipage}[t]{0.27\textwidth}
\promptrolefirst{No search or priority source}
\begin{PromptJSONCompact}
{
 "personal": {"need": "none"},
 "fact_queries": [],
 "priority_source_ids": []
}
\end{PromptJSONCompact}
\end{minipage}
\end{wideprompt}
\caption{Prompt and JSON output examples for the evidence-demand planning module.}
\label{fig:prompt-planning}
\end{figure*}

\begin{figure*}[t]
\noindent
\begin{minipage}[t]{0.485\textwidth}\vspace{0pt}
\begin{wideprompt}[width=\linewidth,equal height group=evermem]{EverMemBench: Multiple-Choice Answering}
\promptrolefirst{User message}
\begin{promptbody}
You are a rigorous question-answering assistant. You will be given retrieved memories from a multi-person group chat and one multiple-choice question with four options. Your task is to choose the single best answer (A/B/C/D) based ONLY on the provided memories.

\promptsubhead{Rules:}
\begin{enumerate}[nosep, leftmargin=1.3em, topsep=1pt]
  \item Use only information explicitly stated in the memories or directly entailed by them. Do NOT use outside knowledge, assumptions, or guesses beyond the memories.
  \item The memories come from group chat conversations involving multiple participants. Pay attention to who said what and when.
  \item If multiple options seem plausible, choose the one most strongly and directly supported by the memories.
  \item If the memories do not provide enough information to be certain, you MUST still pick one option (A/B/C/D). Choose the option that is least inconsistent with the memories.
  \item Pay special attention to timestamps to determine when events occurred.
  \item If memories contain contradictory information, prioritize the most recent memory.
  \item Do NOT output any reasoning, explanation, punctuation, or extra text.
\end{enumerate}

\textbf{Output format (must be followed exactly):}\\
\textbf{Output ONLY a single uppercase letter: A or B or C or D.}

\texttt{[MEMORIES]}\\
\texttt{\{context\}}

\texttt{[QUESTION]}\\
\texttt{\{question\}}

\texttt{[OPTIONS]}\\
\texttt{\{options\}}
\end{promptbody}
\end{wideprompt}
\end{minipage}
\hfill
\begin{minipage}[t]{0.485\textwidth}\vspace{0pt}
\begin{wideprompt}[width=\linewidth,equal height group=evermem]{EverMemBench: Open-Ended Answering}
\promptrolefirst{User message}
\begin{promptbody}
You are an intelligent memory assistant tasked with retrieving accurate information from conversation memories. You will be given retrieved memories from a multi-person group chat and one open-ended question. Your task is to answer the question using ONLY the information in the memories.

\promptsubhead{INSTRUCTIONS:}
\begin{enumerate}[nosep, leftmargin=1.3em, topsep=1pt]
  \item Carefully analyze all provided memories from the group chat.
  \item Pay special attention to timestamps to determine when events occurred.
  \item If the question asks about a specific event or fact, look for direct evidence in the memories.
  \item If memories contain contradictory information, prioritize the most recent memory.
  \item If the question involves time references (like ``last year'', ``two months ago''), calculate the actual date based on the memory's timestamp.
  \item Always convert relative time references to specific dates, months, or years in your answer.
  \item Pay attention to who said what - the memories may involve multiple participants.
  \item The answer should be concise and specific (under 5-6 words when possible).
  \item Do NOT output any reasoning steps, explanations, or extra text beyond the final answer.
\end{enumerate}

\promptsubhead{APPROACH (Think step by step internally):}
\begin{enumerate}[nosep, leftmargin=1.3em, topsep=1pt]
  \item Examine all memories that contain information related to the question.
  \item Examine timestamps and content carefully.
  \item Look for explicit mentions of dates, times, locations, or events that answer the question.
  \item If the answer requires calculation (e.g., converting relative time references), do so.
  \item Formulate a precise, concise answer based solely on the evidence in the memories.
\end{enumerate}

\textbf{Output format (must be followed exactly):}\\
\textbf{Output ONLY the final answer text.}

\texttt{[MEMORIES]}\\
\texttt{\{context\}}

\texttt{[QUESTION]}\\
\texttt{\{question\}}
\end{promptbody}
\end{wideprompt}
\end{minipage}
\caption{Multiple-choice and open-ended answering prompts for EverMemBench.}
\label{fig:prompt-evermem-answering}
\end{figure*}

\begin{figure*}[t]
\begin{wideprompt}{EverMemBench: Open-Ended Judging}
\promptrolefirst{System message}
\begin{promptbody}
You are an expert grader that determines if answers to questions match a gold standard answer.
\end{promptbody}
\promptrole{User message}
\begin{promptbody}
Your task is to label an answer to a question as 'CORRECT' or 'WRONG'. You will be given: (1) a question (about a multi-person group chat), (2) a 'gold' (ground truth) answer, (3) a generated answer, which you will score as CORRECT/WRONG.

The questions are about events, facts, or details mentioned in multi-person group chat conversations. The gold answer is usually a concise answer that includes the key information.

For example: \emph{Question:} What project was announced on January 9th? \quad \emph{Gold answer:} Carbon Emission Accounting Platform

The generated answer might be longer, but you should be generous with your grading - as long as it contains the same key information as the gold answer, it should be CORRECT.

For time-related questions, the gold answer will be a specific date/time. The generated answer might use different formats (e.g., ``May 7th'' vs ``7 May'' vs ``2025-05-07''), but as long as it refers to the same date/time, it should be CORRECT. For the specific window of date, a +/- 1 day difference is acceptable due to timezone processing variations.

For multiple choice questions where the gold answer is a letter (A/B/C/D), the generated answer should match exactly to be CORRECT.

Now grade this:\\
\texttt{Question: \{question\}}\\
\texttt{Gold answer: \{golden\_answer\}}\\
\texttt{Generated answer: \{generated\_answer\}}

\textbf{First, provide a short (one sentence) explanation of your reasoning, then finish with CORRECT or WRONG.}\\
\textbf{Do NOT include both CORRECT and WRONG in your response.}\\
\textbf{Return the label in JSON format with the key ``label'': \texttt{\{\{"label": "CORRECT"\}\}} or \texttt{\{\{"label": "WRONG"\}\}}}
\end{promptbody}
\end{wideprompt}
\caption{Open-ended LLM-as-Judge prompt for EverMemBench.}
\label{fig:prompt-evermem-judging}
\end{figure*}

\begin{figure*}[t]
\noindent
\begin{minipage}[t]{0.485\textwidth}\vspace{0pt}
\begin{wideprompt}[width=\linewidth,equal height group=groupmem]{GroupMemBench: Open-Ended Answering}
\promptrolefirst{System message}
\begin{promptbody}
You are a careful QA agent. Use only the retrieved conversation passages to answer the question. First provide a chain-of-thought reasoning paragraph. Then provide the final answer on a new line using the format:\\
\texttt{Final: <answer>}\\
If the answer is not supported by the retrieved passages, say so in the Final line.
\end{promptbody}
\promptrole{User message}
\begin{promptbody}
\texttt{Asking user: \{asker\_id\}}

\texttt{Question:}\\
\texttt{\{question\}}

\texttt{Retrieved passages:}\\
\texttt{\{context\}}

Answer the question using the retrieved passages.
\end{promptbody}
\end{wideprompt}
\end{minipage}
\hfill
\begin{minipage}[t]{0.485\textwidth}\vspace{0pt}
\begin{wideprompt}[width=\linewidth,equal height group=groupmem]{GroupMemBench: Open-Ended Judging}
\promptrolefirst{System message}
\begin{promptbody}
You are a strict judge evaluating whether an agent's answer matches the gold answer for a question. Consider paraphrases correct if they have the same meaning as the gold answer. First provide a brief reasoning paragraph. Then provide the final judgment on a new line using the format:\\
\texttt{Final: Correct}\\
or\\
\texttt{Final: Incorrect}
\end{promptbody}
\promptrole{User message}
\begin{promptbody}
\texttt{Question:}\\
\texttt{\{question\}}

\texttt{Gold Answer:}\\
\texttt{\{golden\_answer\}}

\texttt{Agent Answer:}\\
\texttt{\{generated\_answer\}}
\end{promptbody}
\promptrole{Runtime suffix}
\begin{promptbody}
Return only a JSON object with a single ``label'' field. Use ``Correct'' or ``Incorrect'' as its value.
\end{promptbody}
\end{wideprompt}
\end{minipage}
\caption{Open-ended answering and judging prompts for GroupMemBench.}
\label{fig:prompt-groupmem}
\end{figure*}

\endgroup

\end{document}